\documentclass{article}
\usepackage[T1]{fontenc}
\usepackage{iclr2027_conference,times}
\iclrfinalcopy %

\usepackage{amsmath,amsfonts,bm}

\def\eqref#1{equation~\ref{#1}}

\def\1{\bm{1}}

\DeclareMathAlphabet{\mathsfit}{\encodingdefault}{\sfdefault}{m}{sl}
\SetMathAlphabet{\mathsfit}{bold}{\encodingdefault}{\sfdefault}{bx}{n}

\newcommand{\R}{\mathbb{R}}

\usepackage{hyperref}

\AtBeginDocument{
  \setlength{\abovedisplayskip}{8pt plus 2pt minus 2pt}
  \setlength{\belowdisplayskip}{8pt plus 2pt minus 2pt}
}
\usepackage{graphicx}
\usepackage{adjustbox}
\usepackage{enumitem}
\usepackage{booktabs}
\usepackage{needspace}
\usepackage{amsfonts}
\usepackage{nicefrac}
\usepackage{microtype}
\usepackage{xcolor}
\usepackage{amsmath}
\usepackage{pifont}
\usepackage{multirow}
\usepackage{colortbl}
\usepackage{url}
\expandafter\def\expandafter\UrlBreaks\expandafter{\UrlBreaks\do\-} %
\usepackage{wrapfig}
\usepackage{tikz}
\usepackage{array}
\newsavebox{\tabRandBox}
\usetikzlibrary{arrows.meta}
\definecolor{radarOriginal}{HTML}{2A78D6}
\colorlet{radarIntact}{radarOriginal}
\definecolor{radarRepl}{HTML}{EB6834}
\newcommand{\on}{\mathrm{on}}
\newcommand{\off}{\mathrm{off}}

\definecolor{table_orange}{RGB}{255,255,255}
\definecolor{table_l_orange}{RGB}{253, 241, 239}
\newcommand{\avg}[1]{\cellcolor{gray!20}#1}
\newcommand{\ie}{\textit{i}.\textit{e}.}
\newcommand{\eg}{\textit{e}.\textit{g}.}

\title{Perturbed Visual Keys and Values as a Contrastive Reference for Multi-Image Reasoning}

\author{Yiyang Liu$^{1}$, Qifan Wang$^{2}$, James Chenhao Liang$^{3}$, Dongfang Liu$^{4}$, \\
\textbf{Ying Nian Wu$^{5}$, Heng Fan$^{6}$, Cheng Han$^{1}$} \\
$^{1}$University of Missouri--Kansas City \quad
$^{2}$Meta \quad
$^{3}$U.S.\ Naval Research Laboratory \\
$^{4}$Purdue University \quad
$^{5}$UCLA \quad
$^{6}$University of North Texas
}

\begin{document}

\maketitle
\fancyhead[L]{}

\begin{abstract}
Multi-image reasoning requires multimodal large language models (MLLMs) to integrate visual evidence across images. However, how cross-image interaction shapes the visual representations used for generation remains unclear. We examine this interaction through visual Keys and Values, which govern how text queries attend to and aggregate visual information. We observe that cross-image interaction changes both components: disabling its induced change in either one lowers accuracy. Describing later-image Keys and Values as coefficients along directions defined by earlier images, we find that cross-image interaction makes more of these coefficients negative. Removing or reversing the negative reconstruction terms in the current representation progressively weakens support for the correct answer. This degradation serves as an effective reference branch for Key-Perturbed Contrastive Decoding (K-PCD) and Value-Perturbed Contrastive Decoding (V-PCD), two training-free methods that contrast original predictions against internally perturbed visual branches at inference time. Across seven models from three families and four multi-image benchmarks, K-PCD and V-PCD achieve the two highest average accuracies and outperform state-of-the-art baselines in cross-model average accuracy on three of four benchmarks. Code is available at \url{https://github.com/comeandcode/Perturbed-KV-Contrastive-Decoding-MultiImage-MLLM}.
\end{abstract}

\section{Introduction}
\label{sec:intro}
Multimodal large language models (MLLMs)~\citep{alayrac2022flamingo,liu2023llava,liu2024llava15,bai2023qwenvl,chen2024internvl,yin2024survey,liu2025re,wang2024m2pt} have made substantial progress in visual understanding, with recent architectures supporting multiple images within a shared context~\citep{li2024llavaonevision,bai2025qwen25vl,zhu2025internvl3,li2024llavainterleave,laurenccon2024matters}. Multi-image reasoning requires models to compare, track, and combine evidence across image boundaries~\citep{jiang2024mantis,zhao2024mirb,wang2025muirbench,fu2024blink,meng2025mmiu}. Under causal attention, tokens from later images can attend directly to earlier ones, providing a pathway for cross-image information exchange. Understanding exactly how this interaction shapes the representations used for generation is crucial for improving multi-image reasoning.

Prior work examines positional effects, information leakage, and depth-dependent interaction patterns in multi-image models. For instance, unidirectional attention induces positional bias~\citep{tian2025sofa}, while block-diagonal masking reduces this bias but impairs reasoning~\citep{tian2025sofa}. Other studies show that joint encoding increases representational similarity~\citep{park2025focus}, delimiter tokens only partially suppress transfer~\citep{lee2026delimscale}, and cross-image mixing varies with depth~\citep{das2026mimic}. Since text-token Queries in a transformer decoder access visual inputs strictly through visual Keys (which govern attention allocation) and visual Values (which supply the retrieved content), naturally, we narrow our focus to ask a more fundamental question: how does cross-image interaction shape the visual Keys and Values?

We first establish visual Keys and Values as functionally consequential sites of cross-image interaction. By comparing ordinary causal computation with a disabled condition (\ie, where direct attention from later-image tokens to earlier-image tokens is masked), we isolate the cross-image-induced change in these representations. With the original causal mask restored, disabling this specific change in either visual Keys or Values alone lowers answer accuracy (\S\ref{sec:cia_functional}). Unlike completely isolating images via attention masks, this links the effect directly to the representations that govern how visual information is attended to and aggregated. To understand the nature of this effect, we further ask:
\textbf{\textit{\ding{172}~What does cross-image interaction do to visual Keys and Values?}} 
Since later images receive information from earlier ones, we measure the interaction-induced changes along directions defined by the earlier images. At both image and token levels, these shifts are consistently negative for Keys in both analyzed models, with Values largely following the same pattern at smaller magnitude. When later-image Keys and Values are fitted in these directions, cross-image interaction makes more of their coefficients negative (\S\ref{sec:predecessor_changes}).

\textbf{\textit{\ding{173}~Does the correct answer depend on the negative reconstruction terms of later-image Keys and Values?}}
This fit identifies negative reconstruction terms in the current representation. Removing or reversing them progressively reduces the correct candidate's mean first-token margin in our Mantis diagnostic (\S\ref{sec:directional_edit}). This observation motivates using the perturbed branch as the reference for contrastive decoding.

Based on these observations, we propose \textbf{Key-Perturbed Contrastive Decoding (K-PCD)} and \textbf{Value-Perturbed Contrastive Decoding (V-PCD)}. In both methods, the perturbed branch edits the negative reconstruction terms of later-image Keys or Values, leaving the images, causal attention mask, and model weights completely unchanged (\S\ref{sec:method}). Across seven models from three families and four multi-image benchmarks, both methods achieve higher overall average accuracy than state-of-the-art inference-time baselines~(\S\ref{subsec:main_results}).

Our contributions are as follows:
\begin{itemize}[noitemsep, topsep=3pt, leftmargin=*]
\item We trace cross-image interaction directly to visual Keys and Values, demonstrating that disabling the cross-image-induced shift in either component impairs answer accuracy.
\item We reveal that cross-image interaction 
shifts later-image Keys, and largely Values, away from earlier images, making negative reconstruction coefficients along earlier-image directions more prevalent. The negative reconstruction terms in the current representation support the correct answer:
removing or reversing them progressively degrades the correct answer's margin.
\item We propose K-PCD and V-PCD, which exploit this internal degradation to form a targeted contrastive reference. Across seven models and four benchmarks, both achieve the two highest overall average accuracies among the evaluated training-free inference-time methods, and both lead in cross-model average accuracy on three of the four benchmarks.
\end{itemize}

\section{Visual Keys and Values Under Cross-Image Interaction}
\label{sec:cia_analysis}
We study how cross-image interaction relates to the visual Keys and Values that text-token Queries read, and refer to the Keys and Values as the two \emph{sites} at which visual representations are measured and edited. We first test whether changes caused by cross-image interaction at these sites contribute to answer accuracy (\S\ref{sec:cia_functional}). We then address \textit{\textbf{\ding{172}}} with two measurements (\S\ref{sec:predecessor_changes}): a paired comparison gives the direction of these changes relative to earlier images, and a single-pass fit expresses each later-image Key and Value as coefficients along the same directions. Finally, we address \textit{\textbf{\ding{173}}} by removing or reversing the negative reconstruction terms and measuring the answer margin (\S\ref{sec:directional_edit}).

\noindent\textbf{Preliminary: Multi-image attention.}
Let $\mathcal I_1,\ldots,\mathcal I_J$ be the visual-token spans of $J$ images in prompt order. Under causal attention~\citep{vaswani2017attention}, a token in image $j$ can attend to visual tokens in images $i<j$. At a subsequent text position $\tau$, the visual contribution to one attention head $o_\tau^{\mathrm{vis}}$ is:
\vspace{-3pt}
\begin{equation}
o_\tau^{\mathrm{vis}}=\sum_{j=1}^{J}\sum_{t\in\mathcal I_j}a_{\tau t}v_t,
\qquad
a_{\tau t}=\frac{\exp(q_\tau^\top k_t/\sqrt{d_h})}
{\sum_{r\leq \tau}\exp(q_\tau^\top k_r/\sqrt{d_h})},
\label{eq:multi_image_attention}
\end{equation}
where $d_h$ is the head dimension and the denominator includes all causally visible tokens. Keys determine the attention weights $a_{\tau t}$, while Values determine the content combined with those weights. Cross-image updates to visual representations can affect both terms.

\noindent\textbf{Disabling cross-image interaction.}
We run two forward passes on the same input. The original condition uses standard causal attention. The disabled condition masks only attention from later-image visual Queries to earlier-image visual Keys. We hold all other inputs, positions, and attention paths fixed. Throughout, cross-image interaction refers to this direct visual-to-visual attention. Text tokens attend to all images in both conditions. Superscripts $\on$ and $\off$ denote the original and disabled conditions, respectively.

\subsection{Cross-Image Changes in Both Keys and Values Affect Answer Accuracy}
\label{sec:cia_functional}
On 200 Mantis examples with LLaVA-OneVision-7B~\citep{li2024llavaonevision}, we disable the cross-image-induced change in one visual component at a time. This follows the causal intervention analyses developed for language models~\citep{vig2020causal,meng2022rome,zhang2024patching} and extended to multimodal models~\citep{basu2024understanding}, restricted here to the visual Key and Value spans. Under the original causal mask, disabling the Key change yields $(K^{\off},V^{\on})$, and disabling the Value change yields $(K^{\on},V^{\off})$. We apply both at every decoder layer during prefill and generation, while text-token Queries and non-visual states evolve under the intervention (Appendix~\ref{app:functional_details}).

\begin{wrapfigure}{r}{0.35\textwidth}
\vspace{-8pt}
\centering
\resizebox{\linewidth}{!}{%
\begin{tikzpicture}[font=\scriptsize, line join=round]
  \def\R{1.62}
  \pgfmathsetmacro{\s}{\R/25}
  \foreach \v in {45,50,55,60,65}{
    \draw[black!12, line width=0.35pt] (0,0) circle ({(\v-40)*\s});
  }
  \foreach \a in {90,210,330}{
    \draw[black!25, line width=0.4pt] (0,0) -- (\a:\R);
  }
  \draw[radarIntact, line width=0.8pt, dash pattern=on 2.5pt off 1.5pt] (0,0) circle ({22.5*\s});
  \draw[radarRepl, line width=0.9pt, fill=radarRepl, fill opacity=0.28]
    (90:{10.5*\s}) -- (210:{14.5*\s}) -- (330:{10.5*\s}) -- cycle;
  \foreach \a/\v in {90/50.5,210/54.5,330/50.5}{
    \fill[radarRepl, draw=white, line width=0.5pt] (\a:{(\v-40)*\s}) circle (1.6pt);
  }
  \node[radarIntact, font=\scriptsize\bfseries, fill=white, inner sep=0.8pt, rounded corners=1pt]
    at (150:{22.5*\s}) {62.5};
  \node[anchor=south, align=center, inner sep=1pt] at (90:\R)
    {$K^{\off}V^{\off}$\\[-1pt]\textbf{50.5}\,{\tiny$(-12.0)$}};
  \node[anchor=north east, align=center, inner sep=1pt] at (210:\R)
    {$K^{\off}V^{\on}$\\[-1pt]\textbf{54.5}\,{\tiny$(-8.0)$}};
  \node[anchor=north west, align=center, inner sep=1pt] at (330:\R)
    {$K^{\on}V^{\off}$\\[-1pt]\textbf{50.5}\,{\tiny$(-12.0)$}};
  \begin{scope}[shift={(0,{-\R-0.24})}, font=\scriptsize]
    \draw[radarIntact, line width=0.8pt, dash pattern=on 2.5pt off 1.5pt]
      (-2.05,0) -- (-1.8,0);
    \node[anchor=west, inner sep=1pt] at (-1.75,0) {$K^{\on}V^{\on}$ (62.5)};
    \draw[radarRepl, line width=0.9pt, fill=radarRepl, fill opacity=0.28]
      (0.3,-0.07) rectangle (0.55,0.07);
    \node[anchor=west, inner sep=1pt] at (0.6,0) {Off conditions};
  \end{scope}
\end{tikzpicture}}
\vspace{-4pt}
\caption{\textbf{Disabling cross-image interaction.}
Superscripts mark whether the K/V change is kept or disabled; parentheses show the
percentage-point change from $K^{\on}V^{\on}$.}
\label{fig:cia_functional}
\vspace{-12pt}
\end{wrapfigure}
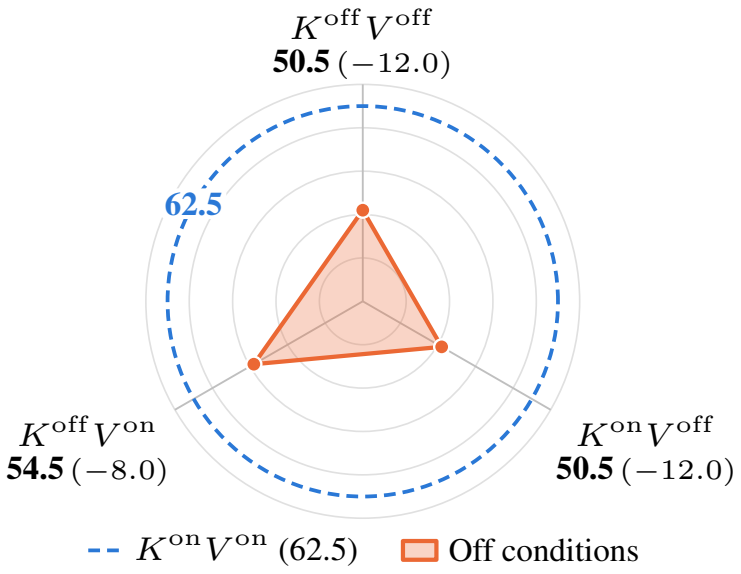

Fig.~\ref{fig:cia_functional} shows that disabling cross-image interaction lowers accuracy from $62.5\%$ to $50.5\%$. Disabling only the Key change reduces it to $54.5\%$, and disabling only the Value change to $50.5\%$, each with its own pattern of correctness transitions (Appendix~\ref{app:functional_details}). Thus, cross-image changes in each component contribute to answer accuracy.

\noindent\textbf{How Keys and Values affect the text readout.}
To see how each component acts, we fix the original text Query at the answer position and decompose the readout change induced by each (Appendix~\ref{app:readout}). Key changes alter the total attention assigned to visual tokens, its distribution between images, and token selection within each image. Value changes alter the aggregated visual content mainly in direction, with the directional component approximately $7\times$ larger in norm than the magnitude component (Tab.~\ref{tab:cia_components}). The two sites thus act through distinct channels, attention allocation and content direction, so we measure and edit them separately. Because these changes are largely directional, \S\ref{sec:predecessor_changes} asks which direction they take relative to earlier images.

\subsection{Later-Image Keys and Values Shift Away from Earlier Images}
\label{sec:predecessor_changes}

\S\ref{sec:cia_functional} establishes that cross-image changes in Keys and
Values affect the answer, but not their geometric structure. We characterize it
with two measurements defined on the same per-image directions. The first
projects the paired change \(x^{\on}-x^{\off}\) onto earlier-image directions
and gives the direction of the change. The second expresses a single
representation as coefficients along these directions; it requires one forward
pass and is therefore available at inference time.

\noindent\textbf{Earlier-image directions.}
Describing how a later image moves relative to those before it requires a
frame, and the images themselves provide one. Let \(x_t^s\) denote the Key or
Value representation of visual token \(t\) under condition \(s\in\{\on,\off\}\), with
Keys taken before rotary position encoding, Values at the Value projection
output, and heads concatenated. Inspired by direction-based representation
analysis~\citep{bolukbasi2016man,kim2018tcav,park2024linear} and
difference-of-means constructions~\citep{marks2024geometry}, we define one
direction per image by averaging within each image and centering
across images:
\begin{equation}
\mu_i^s=\frac{1}{|\mathcal I_i|}\sum_{t\in\mathcal I_i}x_t^s,\qquad
\bar\mu^s=\frac{1}{J}\sum_{k=1}^J\mu_k^s,\qquad
u_i^s=\frac{\mu_i^s-\bar\mu^s}{\|\mu_i^s-\bar\mu^s\|_2},
\label{eq:ccd_reference_directions}
\end{equation}
where \(u_i^s=0\) if the denominator vanishes. Each \(u_i^s\) points from the
shared center toward image \(i\); those with \(i<j\) are the earlier-image
directions of image \(j\). Throughout the paired analysis the directions
are fixed to \(u_i^\off\), so the frame does not change with the pathway being
measured. For \(J=2\), \(u_1=-u_2\), so the frame reduces to a single direction
and the measurement becomes a single-direction projection; the edit in
\S\ref{sec:directional_edit} remains well defined. Tab.~\ref{tab:predecessor_changes}
therefore reports the three- and four-image examples, and
Appendix~\ref{app:predecessor} reports the two-image and all-example splits.

\noindent\textbf{The direction of the induced changes.}
For a token \(t\) in a later image \(j\), we project its change onto each
earlier image's direction:
\begin{equation}
\Delta x_t=x_t^\on-x_t^\off,\qquad
d_{t,i}=\langle\Delta x_t,u_i^\off\rangle,\quad t\in\mathcal I_j,\ i<j.
\label{eq:direct_predecessor_projection}
\end{equation}
A negative \(d_{t,i}\) indicates a change directed away from earlier image
\(i\). We summarize this at two scales. Averaged over an image, with
\(\Delta\mu_j=\mu_j^\on-\mu_j^\off\):
\begin{equation}
D_{\mathrm{earlier}}
=\frac{\operatorname{mean}_{j>1,\,i<j}\langle\Delta\mu_j,u_i^\off\rangle}
{\operatorname{mean}_{j>1}\|\Delta\mu_j\|_2},
\label{eq:image_predecessor_projection}
\end{equation}
and counted over individual tokens:
\begin{equation}
R_{\mathrm{neg}}
=\operatorname{mean}_{j>1,\,i<j,\,t\in\mathcal I_j}
\mathbf{1}[d_{t,i}<0].
\label{eq:token_negative_projection}
\end{equation}
The two are related by
\(\langle\Delta\mu_j,u_i^\off\rangle=|\mathcal I_j|^{-1}\sum_{t\in\mathcal I_j}d_{t,i}\):
the first measures how far the average token moves, the second how widely that
sign is shared. Only together do they separate a shift driven by a few tokens
from one distributed across the image.

\noindent\textbf{Reconstruction coefficients.}
The projections above require both passes, which an inference-time method does
not have; the same directions, however, can describe a single representation
rather than a difference. Stacking them into
\(U_j=[u_1,\ldots,u_{j-1}]^\top\), we reconstruct each later-image token by a
ridge fit~\citep{hoerl1970ridge}:
\begin{equation}\vspace{-3pt}
c_t=(U_jU_j^\top+\lambda I)^{-1}U_jx_t,\qquad
\lambda=0.01.
\label{eq:ccd_coefficients}
\end{equation}
We call the entries of
\(c_t\) the \emph{coefficients} of this fit and \(U_j^\top c_t\) the
corresponding \emph{reconstruction terms} in representation space;
\S\ref{sec:directional_edit} edits the latter. A negative \(c_{t,i}\) gives
token \(t\) a component opposite to \(u_i\), \ie, away from earlier image \(i\).
As the directions need not be orthogonal, the coefficients are joint reconstruction
weights rather than independent projections (Appendices~\ref{app:predecessor}
and~\ref{app:cost_lambda} discuss \(\lambda\)).

\noindent\textbf{How cross-image interaction changes the coefficients.}
Negative coefficients select the reconstruction terms edited in \S\ref{sec:method}, so we examine how cross-image interaction changes them in two steps (last two panels of Tab.~\ref{tab:predecessor_changes}). First, we fit
each condition in its own current directions, as the method does at inference
time, and compare the fraction of negative coefficients. Since the frame is
centered (\(\sum_k(\mu_k-\bar\mu)=0\)), negative coefficients also encode image
distinctness present without cross-image interaction, so the informative
quantity is the change in this fraction between conditions. Second, because
this comparison allows the frame itself to change, we refit both conditions in
the disabled pass's directions \(u_i^\off\) and compare the coefficients one by
one, so that only the representations differ.

\begin{table}[!t]
\centering
\small
\caption{
\textbf{Changes relative to earlier images} on the three- and four-image
Mantis examples (\(n=71\)). Early, middle
and late are thirds of each model's decoder layers (0--8, 9--18 and 19--27 for
LLaVA-OV-7B; 0--7, 8--15 and 16--23 for InternVL3-1B); layer 0 precedes the first
cross-image update and is excluded. Panels follow the order of the text.
Paired change \(x^{\on}-x^{\off}\) projected onto earlier-image directions,
summarized per image (\(D_{\mathrm{earlier}}\), Eq.~\ref{eq:image_predecessor_projection})
and per token (\(R_{\mathrm{neg}}\), Eq.~\ref{eq:token_negative_projection}).
Negative-fraction change: original minus disabled share of negative
coefficients (pp), each condition fit in its own directions
(Tab.~\ref{tab:native_coefficients}).
Coefficients decreasing: share of later-image coefficients with
\(c^{\on}<c^{\off}\), both conditions refit in the disabled pass's directions.
Appendix~\ref{app:predecessor} reports mean coefficient changes, the remaining
example splits, and confidence intervals.
}
\label{tab:predecessor_changes}
\begin{adjustbox}{max width=\textwidth,center}
\begin{tabular}{@{}ll*{12}{>{\centering\arraybackslash}p{0.95cm}}@{}}
\toprule
& &
\multicolumn{3}{c}{Image-level $D_{\mathrm{earlier}}$} &
\multicolumn{3}{c}{Token-level $R_{\mathrm{neg}}$ (\%)} &
\multicolumn{3}{c}{Negative-fraction change (pp)} &
\multicolumn{3}{c}{Coefficients decreasing (\%)} \\
\cmidrule(lr){3-5}\cmidrule(lr){6-8}\cmidrule(lr){9-11}\cmidrule(lr){12-14}
Model & Site & Early & Middle & Late & Early & Middle & Late & Early & Middle & Late & Early & Middle & Late \\
\midrule
LLaVA-OV-7B
& K & $-0.178$ & $-0.220$ & $-0.194$ & 66.5 & 73.5 & 70.8 & $+2.5$ & $+19.1$ & $+11.2$ & 72.2 & 81.9 & 79.9 \\
& V & $-0.069$ & $-0.109$ & $-0.062$ & 58.8 & 64.6 & 59.1 & $+3.4$ & $+21.9$ & $+13.2$ & 61.4 & 70.1 & 62.4 \\
InternVL3-1B
& K & $-0.115$ & $-0.253$ & $-0.255$ & 59.2 & 67.1 & 66.3 & $+2.7$ & $+3.3$ & $+4.6$ & 65.4 & 76.7 & 73.8 \\
& V & $+0.058$ & $-0.140$ & $-0.078$ & 44.5 & 62.6 & 55.4 & $-1.7$ & $+3.7$ & $+2.5$ & 39.2 & 67.5 & 57.8 \\
\bottomrule
\end{tabular}
\end{adjustbox}
\vspace{-5pt}
\end{table}

\noindent\textbf{Cross-image interaction makes negative coefficients more prevalent.} In Tab.~\ref{tab:predecessor_changes}, Key changes point away from earlier images in both models: image means do so at every depth, and \(59.2\%\)--\(73.5\%\) of individual tokens move in the same direction. When each condition is fit in its own directions, cross-image interaction raises the fraction of negative coefficients in 11 of 12 site--depth cells, by up to \(21.9\) pp on these examples and \(28.9\) pp over all examples (Tab.~\ref{tab:native_coefficients}). With the frame held fixed, \(65.4\%\)--\(81.9\%\) of the Key coefficients decrease, so the representations themselves shift in the negative direction even when the directions are unchanged. The effect is largest in middle layers in the token-level and fixed-direction panels for both models; at the image level it peaks in the middle band for LLaVA-OV-7B and in the late band for InternVL3-1B. Values follow the same direction in almost all settings, with smaller paired projections than Keys and a comparable rise in the negative fraction; the only exception is the early band of InternVL3-1B. The consistency across image-level shifts, token-level distributions, and coefficient trends shows that the observed directional movement is broadly distributed across representations rather than being driven by outliers. 

Negative coefficients reflect how later images differ from earlier images and become more prevalent with cross-image interaction. \S\ref{sec:directional_edit} tests how editing the associated reconstruction terms affects the answer margin.

\subsection{Removing or Reversing Negative Reconstruction Terms Weakens the Correct Answer's Margin}
\label{sec:directional_edit}

Reconstruction terms describe current representations along earlier-image directions without a paired run. We test whether removing or reversing negative terms lowers the correct candidate's margin at the first answer position.

\noindent\textbf{Perturbation.}
We apply Eqs.~\ref{eq:ccd_reference_directions}--\ref{eq:ccd_coefficients} to the branch's current representations to obtain \(U_j\) and \(c_t\) (superscripts are dropped, since each branch uses its own current directions). For a later-image token \(x_t\), let \(c_{t,-}=\min(c_t,0)\) elementwise, so that \(U_j^\top c_{t,-}\) collects its negative reconstruction terms. We edit these terms with strength \(\alpha\):
\vspace{-3pt}
\begin{equation}
x_t(\alpha)=x_t-2\alpha\,U_j^\top c_{t,-},
\label{eq:directional_probe}
\end{equation}
which scales the negative reconstruction terms by \(1-2\alpha\), so \(\alpha=-\tfrac12,0,\tfrac12,1\) strengthen, retain, remove, and reverse them. This additive form is the operation used by activation steering~\citep{subramani2022extracting,turner2023activation,li2023iti,zou2023representation,rimsky2024steering}; unlike weight-level editing~\citep{meng2022rome}, it leaves parameters unchanged and affects only the current forward pass. Each operation is applied at all decoder layers during prefill, separately to Keys and Values, with directions and coefficients recomputed from the edited branch at each layer, so the perturbation includes the downstream effects of earlier edits.

\noindent\textbf{Measuring the effect on the answer.}
We run this diagnostic on LLaVA-OV-7B and Qwen2.5-VL-7B, scoring single-token option labels at the first answer position on 64 Mantis multiple-choice examples. Alongside candidate accuracy, we measure the correct answer's margin against the strongest incorrect option, selected under the original branch and held fixed across edits:
\vspace{-3pt}
\begin{equation}
y^- = \mathop{\arg\max}_{y\in\mathcal Y\setminus\{y^\star\}}z_0(y),
\qquad
m_\alpha = z_\alpha(y^\star)-z_\alpha(y^-),
\qquad
g_\alpha=m_0-m_\alpha,
\label{eq:cia_answer_margin}
\end{equation}
where \(y^\star\) is the correct option, \(\mathcal Y\) the option set, and \(z_\alpha\) the next-token logits under strength \(\alpha\), with \(\alpha=0\) giving the original branch. Positive \(g_\alpha\) indicates reduced support for the correct answer relative to the same competitor.

\begin{wraptable}{r}{0.54\textwidth}
\vspace{-12pt}
\centering
\footnotesize
\setlength{\tabcolsep}{3pt}
\caption{\textbf{Prediction effects of editing negative reconstruction terms at all layers} on 64 Mantis examples per model. Accuracy (\%) is the argmax over candidate labels at the first answer position. Margin loss \(g_\alpha\) uses the incorrect competitor selected under the original branch; original mean margins are $0.955$ (LLaVA-OV-7B) and $2.229$ (Qwen2.5-VL-7B). Remove and Reverse act on the negative reconstruction terms. The original row is shared by both sites.}
\label{tab:directional_edit}
\begin{adjustbox}{max width=\linewidth}
\begin{tabular}{llr rr rr}
\toprule
& & & \multicolumn{2}{c}{LLaVA-OV-7B} & \multicolumn{2}{c}{Qwen2.5-VL-7B} \\
\cmidrule(lr){4-5}\cmidrule(lr){6-7}
Site & Operation & \(\alpha\) & Acc. & Mean \(g_\alpha\) & Acc. & Mean \(g_\alpha\) \\
\midrule
--- & Original & $0$ & 57.81 & 0.000 & 79.69 & 0.000 \\
\midrule
K & Strengthen & \(-0.5\) & 50.00 & 0.077 & 64.06 & 0.696 \\
K & Remove & $0.5$ & 54.69 & 0.189 & 62.50 & 0.861 \\
K & Reverse & $1$ & 42.19 & 0.729 & 45.31 & 2.072 \\
\midrule
V & Strengthen & \(-0.5\) & 57.81 & $-0.062$ & 76.56 & 0.063 \\
V & Remove & $0.5$ & 54.69 & 0.327 & 70.31 & 0.553 \\
V & Reverse & $1$ & 51.56 & 0.630 & 31.25 & 2.210 \\
\bottomrule
\end{tabular}
\end{adjustbox}
\vspace{-10pt}
\end{wraptable}

Removal and reversal progressively reduce both accuracy and margins in both models (see Tab.~\ref{tab:directional_edit}). On LLaVA-OV-7B, reversal lowers Key- and Value-side accuracy from \(57.81\%\) to \(42.19\%\) and \(51.56\%\), with mean margin losses of $0.729$ and $0.630$, i.e., \(76\%\) and \(66\%\) of the original mean margin. Qwen2.5-VL-7B shows the same ordering with larger effects: from the original \(79.69\%\), removal lowers accuracy to \(62.50\%\) and \(70.31\%\), and reversal to \(45.31\%\) and \(31.25\%\). Across both models and sites, reversal yields positive losses on \(68.8\%\)--\(78.1\%\) of examples. Appendix~\ref{app:directional_results} reports full results and candidate transitions.
Strengthening also lowers Key-side accuracy, but removal and reversal produce larger margin losses at both sites; on the Value side, strengthening leaves the margin nearly unchanged (mean \(g_\alpha=-0.06\) and \(0.06\) vs.\ \(0.63\) and \(2.21\) for reversal on LLaVA-OV-7B and Qwen2.5-VL-7B).

Together, these results show that the \textbf{negative reconstruction
terms carry support for the correct answer}: removing them lowers its
mean margin, and reversing them lowers it most.
The same margin trend holds on 199 eligible Mantis
examples per model (\S\ref{app:expanded_margin}). Negative terms are also
present with direct cross-image attention disabled (\S\ref{app:negative_term_sources}).
The edit uses the current fit, whose non-orthogonal directions can produce
coupled changes in projections along earlier-image directions.
In decoding, editing negative reconstruction terms also outperforms positive-only and norm-matched random editing in every setting (\S\ref{subsubsec:random_editing}, Tabs.~\ref{tab:random_editing} and~\ref{tab:random_transfer}), yielding the branch contrastive decoding requires.

\section{Contrastive Decoding with Visual Key and Value Perturbations}

\begin{wrapfigure}{r}{0.43\textwidth}
\vspace{-4mm}
\centering
\includegraphics[width=\linewidth]{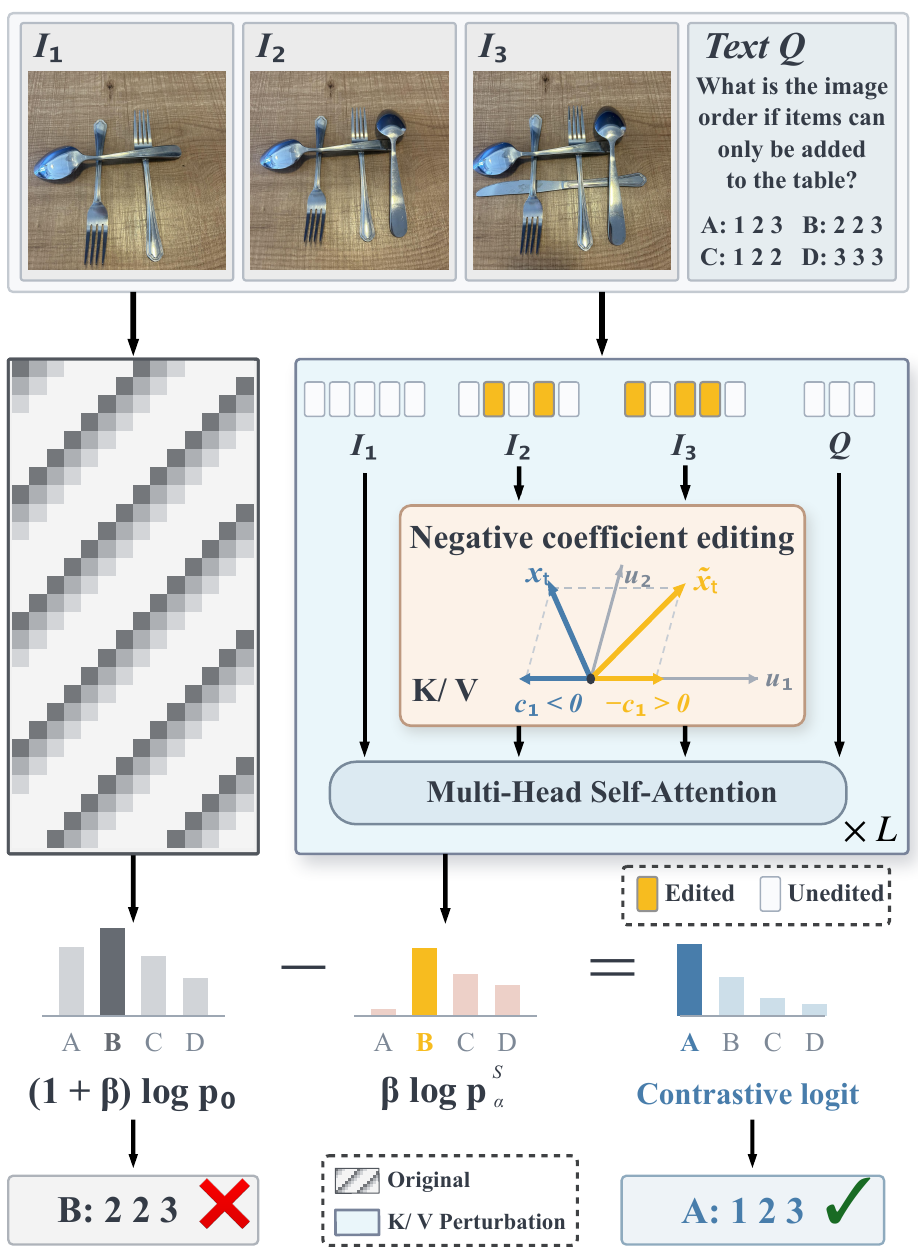}
\vspace{-12pt}
\caption{\textbf{Overview of K-PCD and V-PCD.} Editing is applied to later-image visual Keys (K-PCD) or Values (V-PCD) by editing reconstruction terms with negative coefficients ($c_t<0$) along earlier-image directions. Contrastive decoding penalizes predictions from this degraded branch, amplifying correct candidates.}
\label{fig:pcd_method}
\vspace{-5mm}
\end{wrapfigure}

\label{sec:method}Building on the finding in \S\ref{sec:directional_edit} that reversing negative reconstruction terms reduces the correct answer's margin, we propose \textbf{Key-Perturbed Contrastive Decoding (K-PCD)} and \textbf{Value-Perturbed Contrastive Decoding (V-PCD)} (Fig.~\ref{fig:pcd_method}). Unlike methods altering inputs or attention masks, we directly perturb visual representations to construct the degraded reference branch; \S\ref{subsubsec:attention_masking} compares this choice against an attention-masked reference.

\noindent\textbf{Selective visual perturbation.}
At each decoder layer, earlier-image directions $U_j$ and coefficients $c_t$ (Eqs.~\ref{eq:ccd_reference_directions}--\ref{eq:ccd_coefficients}) are computed from current representations immediately before editing; thus, earlier edits propagate naturally to subsequent layers. For perturbation strength $\alpha\geq0$, we edit the negative reconstruction terms $U_j^\top c_{t,-}$ (\S\ref{sec:directional_edit}):
\vspace{-3pt}
\begin{equation}
\widetilde x_t=x_t-2\alpha U_j^\top c_{t,-},
\quad t\in\mathcal I_j,\ j>1, \alpha\ge 0.
\label{eq:ccd_signed_edit}
\end{equation}

\noindent\textbf{Perturbing visual Keys or Values.}
K-PCD applies Eq.~\ref{eq:ccd_signed_edit} to visual Keys before positional transformation~\citep{su2024roformer}, while V-PCD applies the same operation in Value space with its corresponding means, directions, and coefficients. Direct edits are confined to later-image visual tokens at the chosen projection site, after which attention and representation updates proceed normally without disrupting cross-image attention. For V-PCD, editing along earlier-image directions rather than scaling norms is motivated by direction changes dominating magnitude variations (\S\ref{sec:cia_functional}).

\noindent\textbf{Contrastive decoding against the perturbed visual branch.}
Given input $\xi$, let $p_0(y)$ and $p_\alpha^S(y)$ denote next-token distributions from the original and perturbed branch at site $S\in\{K,V\}$ with strength $\alpha$. Following \citet{leng2024mitigating}, decoding proceeds as:
\vspace{-4pt}
\begin{equation}
y_\tau = \mathop{\arg\max}_{y\in\mathcal V}\big[(1+\beta)\log p_0(y)-\beta\log p_\alpha^S(y)\big],
\label{eq:ccd_decoding}
\end{equation}
where $\beta\geq0$ controls contrast strength. The score margin between a correct--incorrect candidate pair becomes $m_0+\beta(m_0-m_\alpha)$, where $m_\alpha$ is the margin in the perturbed branch (Eq.~\ref{eq:cia_answer_margin}). Since reversal reduces the correct candidate's margin on average (\S\ref{sec:directional_edit}; $g_\alpha>0$ on $68.8\%$--$78.1\%$ of examples across both models and sites), this adjustment favors the correct candidate on average. Here, $\alpha$ controls representation degradation, while $\beta$ governs its decoding penalty.

\section{Experiments}
\label{sec:experimental_setup}

\subsection{Experimental Setup}
\label{subsec:experimental_setup}

\noindent\textbf{Implementation details.}
We evaluate seven pre-trained models from three MLLM families: Qwen2.5-VL-3B/7B~\citep{bai2025qwen25vl}, InternVL3-1B/2B/8B~\citep{zhu2025internvl3}, and LLaVA-OneVision-0.5B/7B~\citep{li2024llavaonevision}, spanning from 0.5B to 8B parameters and different visual-tokenization schemes. We adopt the validation protocol of DelimScaling~\citep{lee2026delimscale} for hyperparameter selection: for each model--benchmark pair, we select the perturbation strength $\alpha$ and contrast strength $\beta$ on a fixed 10\% selection subset and freeze them for full-set evaluation. Baselines that require selection are tuned on the same subset; FOCUS uses its published configurations where available (see Appendix~\ref{app:evaluation_protocol}).

\noindent\textbf{Baselines.}
We compare against three state-of-the-art training-free methods that intervene at different points in multi-image processing: VCD~\citep{leng2024mitigating} (visual-input perturbation), DelimScaling~\citep{lee2026delimscale} (delimiter-based intervention), and FOCUS~\citep{park2025focus} (image-wise prediction aggregation). All methods use the shared evaluation protocol; Appendix~\ref{app:evaluation_protocol} describes each baseline and its configuration selection.

\noindent\textbf{Benchmarks.}
We evaluate multi-image reasoning on Mantis~\citep{jiang2024mantis}, MIRB~\citep{zhao2024mirb}, MuirBench~\citep{wang2025muirbench}, and QBench2~\citep{zhang2024qbenchplus}, using the complete Mantis, MIRB, and MuirBench test splits and the QBench2 development split, containing 217, 969, 2,600, and 1,000 examples, respectively. Appendix~\ref{app:evaluation_protocol} describes their task coverage.

\subsection{Main Results}
\label{subsec:main_results}

\begin{table}[!t]
\small
\centering
\caption{\textbf{Evaluation across four multi-image benchmarks.} Accuracy (\%) under our shared harness and the selection protocols in \S\ref{subsec:experimental_setup}. Averages weight all seven models equally. Bold and underline mark the best and second-best values in each column; tied entries share the same mark, and when the best value is tied, the next distinct value is underlined.}
\label{tab:reproduced_performance}
\setlength{\tabcolsep}{4pt}
\setlength{\aboverulesep}{0pt}
\setlength{\belowrulesep}{0pt}
\renewcommand{\arraystretch}{1.08}
\begin{adjustbox}{max width=\textwidth,center}
\begin{tabular}{ll cc ccc cc >{\columncolor{gray!20}}c}
\toprule
\multirow{2}{*}{Dataset} &
\multirow{2}{*}{Method} &
\multicolumn{2}{c}{Qwen2.5-VL} &
\multicolumn{3}{c}{InternVL3} &
\multicolumn{2}{c}{LLaVA-OV} & \\
\cmidrule(lr){3-4}
\cmidrule(lr){5-7}
\cmidrule(lr){8-9}
& & 3B & 7B & 1B & 2B & 8B & 0.5B & 7B & \multirow{-2}{*}{Average} \\
\midrule
\multirow{5}{*}{Mantis}
& VCD\citep{leng2024mitigating}
& 57.14 & \textbf{71.43}
& \underline{49.77} & 55.76 & 68.20
& 41.01 & 60.83
& 57.73 \\
& DelimScaling\citep{lee2026delimscale}
& 58.53 & 69.12
& 48.85 & \underline{56.22} & 66.82
& 41.01 & \underline{64.52}
& 57.87 \\
& FOCUS\citep{park2025focus}
& \underline{58.99} & \textbf{71.43}
& 47.93 & \textbf{57.60} & 67.28
& \underline{43.32} & 63.13
& 58.53 \\
& \textbf{K-PCD (ours)}
& 58.53 & \textbf{71.43}
& \textbf{53.46} & \underline{56.22} & \underline{70.51}
& \textbf{47.00} & 64.06
& \avg{\textbf{60.17}} \\
& \textbf{V-PCD (ours)}
& \textbf{60.83} & \underline{70.97}
& \underline{49.77} & 53.92 & \textbf{70.97}
& \underline{43.32} & \textbf{64.98}
& \avg{\underline{59.25}} \\
\midrule
\multirow{5}{*}{MIRB}
& VCD\citep{leng2024mitigating}
& 54.39 & \textbf{63.16}
& 33.44 & 43.24 & \textbf{53.97}
& 28.79 & \underline{48.50}
& 46.50 \\
& DelimScaling\citep{lee2026delimscale}
& \underline{56.66} & 62.64
& \textbf{39.53} & 42.11 & 50.36
& \textbf{32.09} & 47.88
& 47.32 \\
& FOCUS\citep{park2025focus}
& 56.24 & 61.40
& \textbf{39.53} & 44.07 & 52.84
& 31.17 & 48.40
& 47.66 \\
& \textbf{K-PCD (ours)}
& \textbf{57.28} & \underline{63.05}
& \underline{38.60} & \underline{44.79} & 52.53
& \underline{31.99} & 48.09
& \avg{\underline{48.05}} \\
& \textbf{V-PCD (ours)}
& \underline{56.66} & 62.54
& 37.56 & \textbf{45.72} & \underline{53.04}
& 31.79 & \textbf{49.43}
& \avg{\textbf{48.11}} \\
\midrule
\multirow{5}{*}{MuirBench}
& VCD\citep{leng2024mitigating}
& \underline{39.31} & 45.42
& \underline{29.62} & \textbf{27.62} & \underline{37.00}
& 24.58 & 33.85
& 33.91 \\
& DelimScaling\citep{lee2026delimscale}
& \textbf{42.00} & \textbf{47.62}
& 28.85 & 27.12 & 35.50
& \textbf{25.50} & \textbf{35.27}
& \textbf{34.55} \\
& FOCUS\citep{park2025focus}
& 34.35 & 45.54
& 28.04 & 26.69 & 36.42
& 24.73 & 34.00
& 32.82 \\
& \textbf{K-PCD (ours)}
& 37.38 & \underline{46.42}
& \textbf{29.73} & \underline{27.46} & \underline{37.00}
& \underline{25.12} & 35.08
& \avg{\underline{34.03}} \\
& \textbf{V-PCD (ours)}
& 37.58 & 46.08
& 28.88 & 27.31 & \textbf{38.69}
& 24.46 & \underline{35.12}
& \avg{34.02} \\
\midrule
\multirow{5}{*}{QBench2}
& VCD\citep{leng2024mitigating}
& \textbf{64.20} & \textbf{76.00}
& 50.20 & \textbf{66.20} & 74.90
& 51.50 & 72.70
& 65.10 \\
& DelimScaling\citep{lee2026delimscale}
& 61.70 & 75.70
& 49.90 & \underline{65.30} & 76.40
& 40.20 & \underline{73.70}
& 63.27 \\
& FOCUS\citep{park2025focus}
& 63.00 & 75.50
& 50.20 & 64.50 & 75.60
& 50.80 & \textbf{73.80}
& 64.77 \\
& \textbf{K-PCD (ours)}
& \underline{63.30} & 75.50
& \underline{50.30} & \underline{65.30} & \textbf{76.70}
& \textbf{52.60} & 73.60
& \avg{\underline{65.33}} \\
& \textbf{V-PCD (ours)}
& 63.20 & \underline{75.90}
& \textbf{51.20} & 65.00 & \underline{76.60}
& \underline{52.30} & 73.50
& \avg{\textbf{65.39}} \\
\bottomrule
\end{tabular}
\end{adjustbox}
\end{table}

\noindent\textbf{Comparison with inference-time baselines.}
K-PCD and V-PCD achieve the two highest overall accuracies in Tab.~\ref{tab:reproduced_performance}: averaged equally over the 28 model--benchmark settings, they reach \(51.89\%\) and \(51.69\%\), compared with \(50.95\%\) for FOCUS, the highest-average baseline in that table. On the held-out samples, K-PCD and V-PCD average \(51.03\%\) and \(51.38\%\), compared with \(50.21\%\) for FOCUS. The gains are \(+0.818\) and \(+1.174\) percentage points, respectively, and both are statistically significant under dependence-preserving resampling (Tab.~\ref{tab:paired_stats}).

The gains are largest on Mantis, where K-PCD reaches \(60.17\%\) against \(58.53\%\) for FOCUS, and are concentrated on the smallest backbones: LLaVA-OV-0.5B and InternVL3-1B improve by \(3.68\%\) and \(3.69\%\) over their strongest baseline. Both methods also lead on MIRB and QBench2, by narrower margins of \(0.2\%\)--\(0.5\%\) over the best baseline average. MuirBench is the exception, where DelimScaling attains the highest average (\(34.55\%\) vs.\ \(34.03\%\) for K-PCD). This gap comes mainly from Qwen2.5-VL-3B (\(42.00\%\) vs.\ \(37.38\%\)); over the remaining six models, K-PCD averages higher than DelimScaling, and both of our methods remain ahead of VCD and FOCUS. When Mantis is split by image count, our methods remain best or tied-best for both two-image and three--four-image inputs (Appendix~\ref{app:image_count}).

\noindent\textbf{Comparison of Key and Value perturbations.}
Both variants exceed FOCUS when averaged separately within each model family,
and neither site dominates. Their cross-model averages are within $0.06\%$ on
MIRB, MuirBench, and QBench2; the clearest gap is on Mantis, where K-PCD leads
by $0.92\%$, driven mainly by the two smallest backbones. V-PCD instead gives
the best accuracy among all evaluated methods in several individual settings,
including InternVL3-8B on Mantis ($70.97\%$), LLaVA-OV-7B on MIRB ($49.43\%$),
and InternVL3-8B on MuirBench ($38.69\%$). The preferred site thus varies with the model and benchmark.

\subsection{Ablation Studies}
\label{subsec:ablations}

\sbox{\tabRandBox}{\footnotesize\setlength{\tabcolsep}{3pt}%
\begin{tabular}{@{}llrrrrr@{}}
\toprule
Model & Site & PCD & \shortstack{All coef.\\reversed} & \shortstack{Positive\\coef.} & Random & $\Delta$ \\
\midrule
LLaVA-OV-7B & K & \textbf{64.06} & \textbf{64.06} & 63.59 & 62.52 & $+1.54$ \\
 & V & \textbf{64.98} & \textbf{64.98} & 64.06 & 64.06 & $+0.92$ \\
InternVL3-8B & K & \textbf{70.51} & 69.59 & 68.66 & 69.89 & $+0.62$ \\
 & V & \textbf{70.97} & 70.05 & 67.28 & 68.97 & $+2.00$ \\
\midrule
\multicolumn{2}{l}{Average} & \textbf{67.63} & 67.17 & 65.90 & 66.36 & $+1.27$ \\
\bottomrule
\end{tabular}}%
\begin{wraptable}{r}{\wd\tabRandBox}
\vspace{-5mm}
\centering
\setcounter{table}{5}
\caption{\textbf{Coefficient selection and random editing} on Mantis using LLaVA-OV-7B and InternVL3-8B.}
\label{tab:random_editing}
\usebox{\tabRandBox}
\vspace{-10pt}
\end{wraptable}
\subsubsection{Coefficient Selection and Random Editing}
\label{subsubsec:random_editing}
To isolate the effect of direction from magnitude, we replace the coefficient-based edit with an isotropic random direction at the same site, matching per-token edit norm and layer coverage at each perturbation strength, using the same contrastive decoding rule. We evaluate on Mantis with LLaVA-OV-7B and InternVL3-8B, with parameters selected on the fixed 10\% selection subset. 
Tab.~\ref{tab:random_editing} reports this independently tuned comparison for the two models. Appendix~\ref{app:random_configs} gives the selected configurations and an additional comparison that also includes Qwen2.5-VL-7B, in which the random control uses the parameters selected for PCD (see Tab.~\ref{tab:random_transfer}).

As seen in Tab.~\ref{tab:random_editing}, PCD (K-PCD or V-PCD at the corresponding site) outperforms random editing for both models, at both K and V, averaging $67.63\%$ against $66.36\%$. Editing only the positive coefficients gives the lowest average accuracy ($65.90\%$), below the four-setting average of random editing, and reversing all coefficients does not exceed PCD in any of the four settings ($67.17\%$ on average). In these settings, the results support selecting negative coefficients along earlier-image directions when constructing the perturbed branch.

\newsavebox{\tabLeftBox}
\newsavebox{\tabRightBox}
\newlength{\tabW}
\newlength{\tabExtra}
\newcommand{\APCDStrut}{\rule[\dimexpr-\dp\strutbox-\tabExtra\relax]{0pt}{\dimexpr\ht\strutbox+\dp\strutbox+2\tabExtra\relax}}

\newcommand{\APCDTab}{%
\begin{tabular*}{\tabW}{@{\extracolsep{\fill}}lccc@{}}
\toprule
Benchmark & A-PCD & K-PCD & V-PCD \\
\midrule
\APCDStrut Mantis & 56.49 & \underline{57.22} & \textbf{58.16} \\
\APCDStrut MIRB & 47.83 & \textbf{47.88} & \underline{47.85} \\
\APCDStrut MuirBench & 33.78 & \underline{34.00} & \textbf{34.02} \\
\APCDStrut QBench2 & \textbf{65.65} & 65.00 & \underline{65.49} \\
\midrule
Average & 50.94 & \underline{51.03} & \textbf{51.38} \\
\bottomrule
\end{tabular*}}

\begin{table}[t]
\centering
\footnotesize
\setlength{\tabcolsep}{2pt}
\setlength{\tabW}{0.485\textwidth}
\setlength{\extrarowheight}{0pt}%
\sbox{\tabLeftBox}{%
\begin{tabular*}{\tabW}{@{\extracolsep{\fill}}llrrr@{}}
\toprule
Model & Benchmark & K-PCD & V-PCD & Joint \\
\midrule
LLaVA-OV-7B & Mantis & 64.06 & \textbf{64.98} & \underline{64.52} \\
 & MuirBench & \textbf{34.83} & \underline{34.50} & 33.00 \\
 & MIRB & \underline{48.50} & \textbf{48.67} & 48.17 \\
\midrule
InternVL3-8B & Mantis & \underline{70.51} & \textbf{70.97} & 70.05 \\
 & MuirBench & 37.83 & \textbf{39.83} & \underline{38.00} \\
 & MIRB & \underline{50.33} & \textbf{50.67} & 50.17 \\
\midrule
\multicolumn{2}{l}{Average} & \underline{51.01} & \textbf{51.60} & 50.65 \\
\bottomrule
\end{tabular*}}%
\setlength{\tabExtra}{0pt}%
\sbox{\tabRightBox}{\APCDTab}%
\setlength{\tabExtra}{\dimexpr(\ht\tabLeftBox+\dp\tabLeftBox-\ht\tabRightBox-\dp\tabRightBox)/8\relax}%
\sbox{\tabRightBox}{\APCDTab}%
\setcounter{table}{3}
\begin{minipage}[t]{\tabW}
\centering
\caption{\textbf{Single-site vs.\ joint editing.}\strut}
\label{tab:design_variants}
\usebox{\tabLeftBox}
\end{minipage}\hfill
\begin{minipage}[t]{\tabW}
\centering
\caption{\textbf{A-PCD vs.\ K-PCD and V-PCD.}\strut}
\label{tab:apcd}
\usebox{\tabRightBox}
\end{minipage}
\end{table}

\subsubsection{Single-Site and Joint Editing}
\label{subsubsec:joint_editing}

Since both Key and Value perturbations yield useful contrasts, we next ask whether combining them improves on either alone. The joint variant edits negative reconstruction terms in both Keys and Values within a single perturbed branch. We evaluate LLaVA-OV-7B and InternVL3-8B on all Mantis examples and fixed 600-example subsets of MuirBench and MIRB, each variant selecting its parameters on the same 10\% selection subset. Joint editing averages $50.65\%$, below K-PCD ($51.01\%$) and V-PCD ($51.60\%$; Tab.~\ref{tab:design_variants}). It trails V-PCD in all six settings and K-PCD in four, and falls $1.83\%$ short of the better single-site variant on MuirBench for both models. One possible reason is that the two edits interact: the Key edit changes the attention weights with which the edited Values are aggregated. Since each single-site reversal already removes much of the correct answer's margin (Tab.~\ref{tab:directional_edit}), compounding the two may also lower the competing candidates, and the contrastive gain $\beta(m_0-m_\alpha)$ in Eq.~\ref{eq:ccd_decoding} shrinks when the reference degrades all candidates alike. A single-site perturbation thus gives the more selective reference.

\subsubsection{Attention Masking as the Reference Branch}
\label{subsubsec:attention_masking}
A simpler way to weaken cross-image evidence is to mask it. \textbf{Attention-Perturbed Contrastive Decoding (A-PCD)} uses the disabled condition of \S\ref{sec:cia_analysis} as its reference branch, substituting $p^{\off}(y)$ for $p_\alpha^S(y)$ in Eq.~\ref{eq:ccd_decoding}, with $\beta$ selected on the same subset. On held-out examples (Tab.~\ref{tab:apcd}), A-PCD averages $50.94\%$, above FOCUS ($50.21\%$) but below K-PCD ($51.03\%$) and V-PCD ($51.38\%$). Neither difference is significant at the $0.05$ level after Holm correction ($+0.09$ pp, $p=0.377$; $+0.44$ pp, $p=0.058$; Appendix~\ref{app:apcd}). The gains concentrate on Mantis ($+0.73$/$+1.67$ pp), with A-PCD ahead on QBench2. Unlike A-PCD, K-PCD and V-PCD leave the causal mask intact and edit the representations directly.

\section{Related Work}
\label{sec:related_work}

\subsection{Contrastive Decoding with a Degraded Branch}
Contrastive decoding contrasts a model's prediction with a degraded reference branch to mitigate hallucination. Hallucination in vision-language models has been surveyed by \citet{bai2024hallucination} and is assessed using protocols such as CHAIR and POPE~\citep{rohrbach2018chair,li2023pope}. Existing reference constructions include \textit{model-side} methods using smaller models or earlier layers~\citep{li2023contrastive,chuang2024dola}; \textit{input-side} methods using image noise, disturbance instructions, context removal, text-only predictions, or locally grounded visual regions~\citep{leng2024mitigating,wang2024icd,shi2024cad,favero2024m3id,chen2024halc}; and \textit{token-side} methods such as SID, which retains the least important visual tokens after early layers to form its reference branch~\citep{huo2025sid}. Related attention-based decoding methods include OPERA, which combines an over-trust penalty with retrospection-allocation~\citep{huang2024opera}, and PAI, which combines image-attention amplification with text-only logit correction~\citep{liu2024pai}. In multi-image settings, recent approaches isolate images against noise~\citep{park2025focus} or mask text-to-text attention~\citep{park2026revealing}. We take a complementary route to constructing a contrastive reference: intervening directly on visual Keys or Values. Our Key-Perturbed and Value-Perturbed Contrastive Decoding (K-PCD and V-PCD) keep the original inputs, causal mask, token sequence, and model weights intact, deriving the reference branch by perturbing later-image Keys or Values along earlier-image directions.

\subsection{Interpreting Visual Representations Inside MLLMs}
Our analysis also complements literature on how MLLMs internally represent and route visual content. \citet{basu2024understanding} extend causal tracing / activation patching from text-only models~\citep{vig2020causal,meng2022rome,zhang2024patching} to multimodal models, whereas \citet{zhang2025crossmodal} use attention knockout to analyze cross-modal information transfer. Other work analyzes depth-wise token consumption to guide pruning~\citep{chen2024fastv} or decomposes visual encoders into text-aligned concepts~\citep{gandelsman2024interpreting}. A parallel line of work describes internal states through linear directions, identified by concept-based probing or difference-of-means constructions~\citep{bolukbasi2016man,kim2018tcav,park2024linear,marks2024geometry}, and steers model behavior by adding such directions to activations at inference time~\citep{subramani2022extracting,turner2023activation,li2023iti,zou2023representation,rimsky2024steering}. We adopt the same additive, inference-time intervention, but build the directions from the images themselves rather than from labeled concepts, and edit later-image Keys and Values to form a contrastive reference rather than the final prediction.

\section{Conclusion}
\label{sec:conclusion}

We study how cross-image interaction shapes the visual Keys and Values underlying multi-image reasoning. Cross-image changes in both components affect answer accuracy, and along earlier-image directions these changes are consistently negative for Keys in both analyzed models, with Values following in almost all settings. Removing or reversing negative reconstruction terms progressively reduces the correct answer's margin. Building on this, K-PCD and V-PCD construct degraded references directly from the visual representations and achieve the two highest overall average accuracies among the evaluated inference-time methods across seven models and four benchmarks. More broadly, representation-level visual perturbation offers an effective, training-free framework for multi-image reasoning in MLLMs.

\clearpage

\subsection*{Acknowledgments}
This work was funded by the National Science Foundation under Grant No.~2450068. The computing in this work was partially conducted through the NCSA Delta CPU and GPU through allocation CIS250460 from the Advanced Cyberinfrastructure Coordination Ecosystem: Services \& Support (ACCESS) program, which is supported by U.S.\ National Science Foundation grants No.~2138259, No.~2138286, No.~2138307, No.~2137603, and No.~2138296.

\subsection*{AI use statement}
AI assistance was used to polish the manuscript text, write code, and help run the experiments for this work. All AI-assisted text, code, and experimental outputs were reviewed and verified by the authors.

\subsection*{Ethics statement}
This work studies inference-time methods using existing models and established visual question-answering benchmarks. It does not collect new human-subject data. The methods inherit the capabilities and limitations of the underlying models and datasets; the reported benchmark improvements concern answer accuracy and do not establish suitability for safety-critical decisions.

\subsection*{Reproducibility statement}
K-PCD and V-PCD are implemented in PyTorch~\citep{paszke2019pytorch}. Experiments are conducted on NVIDIA RTX 6000 Ada 48GB GPUs. Code is available at \url{https://github.com/comeandcode/Perturbed-KV-Contrastive-Decoding-MultiImage-MLLM}. Implementation details are included in \S\ref{subsec:experimental_setup}, and the analysis protocols in Appendices~\ref{app:readout}--\ref{app:directional_results}.

\bibliography{iclr2027_conference}
\bibliographystyle{iclr2027_conference}

\clearpage
\appendix
\renewcommand{\thesection}{S\arabic{section}}
\renewcommand{\thetable}{S\arabic{table}}
\renewcommand{\thefigure}{S\arabic{figure}}
\renewcommand{\theHsection}{S\arabic{section}}
\renewcommand{\theHtable}{S\arabic{table}}
\renewcommand{\theHfigure}{S\arabic{figure}}
\setcounter{table}{0}
\setcounter{figure}{0}
\newcommand{\appendixTableSuffix}[1]{%
  \addtocounter{table}{-1}%
  \renewcommand{\thetable}{S\arabic{table}#1}%
  \renewcommand{\theHtable}{S\arabic{table}#1}%
}
\centerline{\textbf{SUMMARY OF THE APPENDIX}}

This appendix presents additional analyses, experimental details, and results:
\begin{itemize}[leftmargin=*]
\setlength\itemsep{-0.4mm}
\item \S\ref{app:more-rw} includes more \textbf{related work} discussions on cross-image interaction.
\item \S\ref{app:readout} provides the \textbf{detailed text readout analysis}, decomposing Key-induced changes into attention allocation and Value-induced changes into aggregated visual content.
\item \S\ref{app:functional_details} gives \textbf{details of disabling the cross-image changes in Keys and Values}, including answer-margin and correctness-transition statistics.
\item \S\ref{app:predecessor} details the \textbf{measurements along earlier-image directions}, covering the paired projection changes, the fixed-direction coefficient comparison, and the coefficient signs within a single forward pass.
\item \S\ref{app:directional_results} reports the \textbf{full results for editing negative reconstruction terms}, detailing the effects of strengthening, removing, and reversing these components across all layers.
\item \S\ref{app:design_ablations} presents \textbf{additional design ablations}, covering joint Key and Value perturbations, Query gating, editing the shared hidden representation, and the attention-masked reference branch (A-PCD).
\item \S\ref{app:image_count} reports \textbf{performance with more input images}, splitting Mantis by image count.
\item \S\ref{app:cost_lambda} reports \textbf{efficiency and sensitivity to $\lambda$} on LLaVA-OV-7B.
\item \S\ref{app:random_configs} lists the \textbf{random editing details}, including selected configurations and parameter-transfer results.
\item \S\ref{app:evaluation_protocol} describes the \textbf{evaluation protocol} and reports significance tests, comparisons with vanilla decoding and DEGAP, and cross-benchmark transfer results.
\item \S\ref{appendix:social} discusses the \textbf{social impact} of this work, covering its potential benefits and dual-use risks.
\item \S\ref{Appendix:License} lists the \textbf{asset licenses and usage terms} of the models and benchmarks used in this work.
\item \S\ref{app:limitations} outlines \textbf{limitations and future work}, discussing computational scalability, dynamic hyperparameter routing, and extensions to video-language tasks.
\end{itemize}

\section{Additional Discussion of Prior Work on Cross-Image Interaction in MLLMs}\label{app:more-rw}
Understanding how images interact inside a shared context is crucial for multi-image reasoning. Existing studies characterize this interaction at the \textit{position-level} to mitigate order bias~\citep{tian2025sofa}, the \textit{flow-level} to measure or regulate transfer between images~\citep{park2025focus,lee2026delimscale}, and the \textit{layer-level} to map cross-image mixing depth~\citep{das2026mimic}. Our focus is on how cross-image interaction changes visual Keys and Values, through which text-token Queries access visual tokens. We investigate this functional interface directly: establishing the causal relevance of both components (\S\ref{sec:cia_functional}), characterizing the geometric shifts relative to earlier images induced by cross-image attention (\S\ref{sec:predecessor_changes}), and demonstrating how targeted edits on negative reconstruction terms degrade correct-answer margins (\S\ref{sec:directional_edit}) to motivate our contrastive decoding framework.

\section{Detailed Text Readout Analysis}
\label{app:readout}

This appendix provides the detailed readout analysis summarized in \S\ref{sec:cia_functional}. It uses LLaVA-OneVision-7B on the same 200 Mantis examples (a fixed random subset, seed 42) across all 28 decoder layers. The original and disabled conditions are defined in \S\ref{sec:cia_analysis}.

For the readout analysis, we fix the original text Query at the final prompt position, which predicts the first answer token. Let $\mathcal{R}(Q,K,V)$ denote the multi-head attention output after head concatenation and the output projection $W_O$, before residual addition. Its softmax includes all causally visible tokens, including non-visual tokens. We construct $\bar K^{\off}$ and $\bar V^{\off}$ by substituting the corresponding visual positions from the disabled condition into the original Key and Value tensors, retaining the original non-visual positions; $\bar K^{\on}=K^{\on}$ and $\bar V^{\on}=V^{\on}$. At each layer, we isolate the representational changes:
\begin{equation}
\begin{aligned}
o^{s,s'} &= \mathcal{R}(Q^{\on},\bar K^{s},\bar V^{s'}),
\qquad s,s'\in\{\on,\off\}, \\
\delta_K &= o^{\on,\on}-o^{\off,\on},
\qquad
\delta_V = o^{\on,\on}-o^{\on,\off}.
\end{aligned}
\label{eq:cia_compositions}
\end{equation}
Thus, $\delta_K$ isolates the effect of changing visual Keys while fixing Queries and Values, whereas $\delta_V$ isolates the effect of changing visual Values under identical attention weights. Here, we use post-RoPE~\citep{su2024roformer} Queries and Keys, projected Values, and the model's attention scaling and grouped-query head mapping~\citep{ainslie2023gqa}.

The following subsections decompose each $\delta_S$, $S\in\{K,V\}$, into component vectors $\delta_{S,f}$. We report their normalized magnitudes and signed projections onto the corresponding total change as:
\begin{equation}
\nu_{S,f}=\frac{\lVert \delta_{S,f}\rVert_2}{\lVert o^{\on,\on}\rVert_2},
\qquad
\rho_{S,f}=\frac{\langle \delta_{S,f},\delta_S\rangle}{\lVert\delta_S\rVert_2^2}.
\label{eq:cia_component_metrics}
\end{equation}
Component vectors sum to the total change; their norms need not add. The signed projections sum to one when defined, but may be negative or exceed one. All vector comparisons are made after $W_O$. We first compute each metric per example and layer, average over valid layers within early, middle, and late depth thirds, and then average equally across examples. Depth thirds are defined by $(\ell+1/2)/28$ for zero-indexed layer $\ell$. Readout confidence intervals use 2,000 percentile bootstrap resamples of examples~\citep{efron1993bootstrap}.

\subsection{Changes in Attention Allocation}
\label{sec:cia_keys}

Visual Keys can change the readout at three levels: the total attention assigned to visual tokens, its distribution between images, and token selection within each image. To separate these effects, consider one attention head and let $a^{s}_{t}$ be its attention weight at token $t$ with Query $Q^{\on}$ and Key source $\bar K^{s}$, $s\in\{\on,\off\}$. For image spans $\mathcal I_1,\ldots,\mathcal I_J$ and their union $\mathcal I$, define:
\begin{equation}
\begin{aligned}
M^{s} &= \sum_{t\in\mathcal I}a^{s}_{t},
\qquad
p^{s}_{j}=\frac{\sum_{t\in\mathcal I_j}a^{s}_{t}}{M^{s}},\\
\bar v^{s}_{j} &= \frac{\sum_{t\in\mathcal I_j}a^{s}_{t}v^{\on}_{t}}{M^{s} p^{s}_{j}}.
\end{aligned}
\label{eq:cia_attention_factors}
\end{equation}
Here $M^{s}$ is the visual attention mass, $p^{s}_{j}$ is image $j$'s share of that mass, and $\bar v^{s}_{j}$ is its conditional Value readout. Let $\bar v_{\mathrm{nv}}$ be the conditional readout over non-visual tokens. Because the Query and non-visual Keys and Values are fixed, this conditional readout is unchanged when visual Keys are replaced with $\bar K^{\off}$. The complete head output therefore factors as:
\begin{equation}
F(M^{s},p^{s},\bar v^{s})=(1-M^{s})\bar v_{\mathrm{nv}}+M^{s}\sum_j p^{s}_{j}\bar v^{s}_{j}.
\label{eq:cia_attention_factorization}
\end{equation}
We average the marginal vector changes over all six substitution orders, sharing interactions symmetrically. 

Tab.~\ref{tab:cia_components} shows that the allocation of attention between visual and non-visual tokens is the largest component of the Key-induced readout change in every depth band. The corresponding mean signed projections $\rho$ decrease from $0.760$ in early layers to $0.598$ in late layers, while the between-image component grows from $0.046$ to $0.153$. These results locate the Key-side effect at multiple levels of allocation, with changes in the visual attention mass producing the largest average readout component.

\begin{table}[!t]
\centering
\small
\setlength{\tabcolsep}{5pt}
\caption{\textbf{Components of the fixed-Query readout change.} Mean normalized magnitudes $\nu$ from Eq.~\ref{eq:cia_component_metrics}, with 95\% bootstrap confidence intervals, on 200 examples. All entries report $100\nu$; the signed projections $\rho$ are reported in the text. Component norms are measured after head concatenation and $W_O$. Early, middle, and late are thirds of the 28 decoder layers of LLaVA-OV-7B.}
\label{tab:cia_components}
\begin{tabular}{lccc}
\toprule
Component & Early & Middle & Late \\
\midrule
K: visual/non-visual mass
& 3.81 [3.67, 3.96] & 4.84 [4.64, 5.05] & 4.39 [4.17, 4.63] \\
K: between images
& 1.14 [1.09, 1.18] & 2.05 [1.98, 2.12] & 2.28 [2.09, 2.49] \\
K: within-image tokens
& 1.40 [1.36, 1.44] & 2.44 [2.35, 2.54] & 2.55 [2.43, 2.68] \\
\midrule
V: magnitude
& 0.188 [0.181, 0.195] & 0.501 [0.479, 0.526] & 0.412 [0.378, 0.448] \\
V: direction
& 1.35 [1.31, 1.39] & 3.56 [3.41, 3.73] & 3.07 [2.83, 3.33] \\
\bottomrule
\end{tabular}
\end{table}

\subsection{Changes in Aggregated Visual Content}
\label{sec:cia_values}

We next hold the entire attention distribution fixed and examine how Value changes affect the content it aggregates. At each visual token and Key/Value head, write $v^{s}=n^{s}e^{s}$, where $n^{s}=\lVert v^{s}\rVert_2$ and $e^{s}$ is its unit direction. The symmetric decomposition:
\begin{equation}
\begin{aligned}
\Delta v_{\mathrm{mag}} &= \tfrac12(n^{\on}-n^{\off})(e^{\on}+e^{\off}), \\
\Delta v_{\mathrm{dir}} &= \tfrac12(n^{\on}+n^{\off})(e^{\on}-e^{\off})
\end{aligned}
\label{eq:cia_value_factorization}
\end{equation}
satisfies $\Delta v_{\mathrm{mag}}+\Delta v_{\mathrm{dir}}=v^{\on}-v^{\off}$. Linearity after projection gives $\delta_{V,\mathrm{mag}}+\delta_{V,\mathrm{dir}}=\delta_V$. 

Directional changes dominate this decomposition across all three depth bands (Tab.~\ref{tab:cia_components}). Their mean normalized magnitude is approximately seven times that of magnitude changes. Thus, the effect of cross-image attention on Value readout is expressed predominantly through changes in Value direction.

We also examine how contributions from different image positions combine. Under fixed original attention $a^{\on}$, define:
\begin{equation}
\begin{aligned}
\mathbf r^{s}_{j} &= W_O\operatorname{Concat}_h\!\left[
\sum_{t\in\mathcal I_j}a^{\on}_{h,t}v^{s}_{g(h),t}
\right], \\
\kappa^{s} &= \frac{\lVert\sum_j \mathbf r^{s}_{j}\rVert_2}{\sum_j\lVert \mathbf r^{s}_{j}\rVert_2},
\end{aligned}
\label{eq:cia_coherence}
\end{equation}
where $g(h)$ maps a Query head to its Key/Value head. The coherence $\kappa^{s}$ measures how much of the summed contribution norms remain after vector addition. The coherence is lower with original Values than with disabled-condition Values in every depth band: the mean paired difference $\kappa^{\on}-\kappa^{\off}$ is $-0.0030$ $[-0.0031, -0.0028]$ in early, $-0.0293$ $[-0.0307, -0.0280]$ in middle, and $-0.0026$ $[-0.0038, -0.0014]$ in late layers (95\% bootstrap CIs over examples). Cross-image interaction therefore also changes the geometry with which image contributions combine, most strongly in middle layers.

\section{Details of Disabling Cross-Image Changes in Keys and Values}
\label{app:functional_details}

The experiment disabling the component-specific cross-image changes uses LLaVA-OneVision-7B on a fixed random subset of 200 Mantis examples (seed 42), using float16, matched scaled dot-product attention (SDPA) mask implementations, and greedy generation capped at 32 tokens. The condition disabling the Key change supplies post-RoPE visual Keys $K^{\off}$ and visual Values $V^{\on}$; the condition disabling the Value change supplies the converse combination. These tensors are supplied at every decoder layer during both prefill and generation, while non-visual states evolve naturally under the intervention. A joint condition supplying $(K^{\off},V^{\off})$ reaches $50.5\%$ accuracy, matching the fully disabled condition. For the answer-margin analysis, we use the 184 eligible multiple-choice examples where the option label is a single token at the original prompt boundary. The incorrect competitor is selected under the original condition and held fixed (Eq.~\ref{eq:cia_answer_margin}). Disabling the Key change reduces the mean margin by $0.504$, affecting $66.3\%$ of examples. Disabling the Value change reduces the mean margin by $0.638$, affecting $64.7\%$ of examples, compared with $0.688$ when cross-image interaction is fully disabled. In full generation, disabling the Key change turns 27 correct answers into incorrect ones (and corrects 11), while disabling the Value change yields 34 such errors (and corrects 10).

\section{Measurements Along Earlier-Image Directions}
\label{app:predecessor}

Tab.~\ref{tab:predecessor_changes} uses the direct projection measurements defined in Eqs.~\ref{eq:direct_predecessor_projection}--\ref{eq:token_negative_projection}. Earlier-image directions are constructed from the disabled condition and held fixed. For every later-image token \(t\) and earlier image \(i<j\), we compute \(d_{t,i}=\langle x_t^\on-x_t^\off,u_i^\off\rangle\).

For each example and layer, the image-level score averages \(\langle\Delta\mu_j,u_i^\off\rangle\) over all earlier-image pairs \(i<j\) and normalizes it by the mean image-level change magnitude. The token-level score is the fraction of eligible token--earlier-image pairs with \(d_{t,i}<0\). Both model captures contain 216 Mantis examples with two to four images and no failed examples. The two models are run in different precisions: LLaVA-OneVision-7B in float16 with 28 decoder layers (0--27) and InternVL3-1B in bfloat16 with 24 decoder layers (0--23). Captured token-block means agree with the independently recorded image means to within \(1.53\times10^{-5}\) in both models.

\subsection{Fixed-Direction Coefficient Comparison}

The rightmost panel of Tab.~\ref{tab:predecessor_changes} compares the fitted reconstruction coefficients of the two conditions using fixed earlier-image directions. The directions and the ridge fit follow Eqs.~\ref{eq:ccd_reference_directions} and~\ref{eq:ccd_coefficients}, built from the disabled condition and applied unchanged to both conditions. This ensures that the directions remain constant and only the representations differ. For each later-image token \(t\) and coefficient \(i<j\), we compute \(c_t^\on\) and \(c_t^\off\) and report the fraction of coefficients with \(c_t^\on<c_t^\off\).

Since each \(u_i\) is a unit vector, \(\operatorname{tr}(U_jU_j^\top)=j-1\), so the ridge constant \(\lambda=0.01\) in Eq.~\ref{eq:ccd_coefficients} equals the trace-normalized term \(0.01\operatorname{tr}(U_jU_j^\top)/(j-1)\); degenerate directions with \(u_i=0\) simply reduce the effective rank of \(U_j\).

\begin{table}[!t]
\centering
\small
\setlength{\tabcolsep}{4pt}
\caption{\textbf{Fixed-direction coefficient comparison.} Percentage of later-image coefficients with \(c^{\on}<c^{\off}\), alongside 95\% bootstrap confidence intervals over examples, and the mean coefficient change \(c^{\on}-c^{\off}\). Both conditions are refitted in the disabled condition's earlier-image directions. Layer 0 is excluded to match the main analysis.}
\label{tab:shared_dictionary_full}
\begin{adjustbox}{max width=\textwidth,center}
\begin{tabular}{@{}ll*{3}{>{\centering\arraybackslash}p{2.5cm}}*{3}{>{\centering\arraybackslash}p{1.3cm}}@{}}
\toprule
& & \multicolumn{3}{c}{Coefficients decreasing (\%)} &
    \multicolumn{3}{c}{Mean \(c^{\on}-c^{\off}\)} \\
\cmidrule(lr){3-5}\cmidrule(lr){6-8}
Model & Site & Early & Middle & Late & Early & Middle & Late \\
\midrule
\multicolumn{8}{@{}l}{\textit{All examples} ($n=216$)}\\
LLaVA-OV-7B   & K & 74.2 [71.9, 76.2] & 77.8 [74.7, 80.8] & 72.6 [68.7, 76.3] & $-0.160$ & $-1.203$ & $-1.260$ \\
              & V & 61.4 [60.0, 62.7] & 66.8 [64.3, 69.1] & 58.4 [57.0, 59.9] & $-0.016$ & $-0.274$ & $-0.098$ \\
InternVL3-1B  & K & 66.7 [65.2, 68.2] & 78.1 [75.8, 80.3] & 75.4 [71.9, 79.1] & $-0.180$ & $-1.065$ & $-1.546$ \\
              & V & 40.0 [38.5, 41.6] & 67.9 [65.6, 70.3] & 57.3 [55.5, 59.2] & $+0.015$ & $-0.245$ & $-0.110$ \\
\midrule
\multicolumn{8}{@{}l}{\textit{Two images} ($n=145$)}\\
LLaVA-OV-7B   & K & 75.1 [72.3, 78.0] & 75.8 [71.6, 79.8] & 69.0 [63.4, 74.5] & $-0.138$ & $-0.947$ & $-0.913$ \\
              & V & 61.4 [59.5, 63.0] & 65.1 [61.8, 68.3] & 56.4 [54.6, 58.2] & $-0.014$ & $-0.220$ & $-0.064$ \\
InternVL3-1B  & K & 67.3 [65.4, 69.2] & 78.8 [75.7, 81.6] & 76.2 [71.9, 80.4] & $-0.158$ & $-0.972$ & $-1.412$ \\
              & V & 40.3 [38.4, 42.3] & 68.1 [65.0, 71.1] & 57.1 [54.8, 59.4] & $+0.013$ & $-0.216$ & $-0.076$ \\
\midrule
\multicolumn{8}{@{}l}{\textit{Three or four images} ($n=71$)}\\
LLaVA-OV-7B   & K & 72.2 [68.9, 75.4] & 81.9 [78.7, 85.0] & 79.9 [76.0, 83.6] & $-0.204$ & $-1.728$ & $-1.970$ \\
              & V & 61.4 [59.8, 63.1] & 70.1 [67.4, 72.7] & 62.4 [60.6, 64.2] & $-0.020$ & $-0.385$ & $-0.166$ \\
InternVL3-1B  & K & 65.4 [63.0, 67.7] & 76.7 [73.5, 79.9] & 73.8 [68.2, 79.1] & $-0.226$ & $-1.254$ & $-1.819$ \\
              & V & 39.2 [37.1, 41.4] & 67.5 [64.3, 70.9] & 57.8 [54.7, 60.8] & $+0.017$ & $-0.303$ & $-0.180$ \\
\bottomrule
\end{tabular}
\end{adjustbox}
\end{table}

Tab.~\ref{tab:shared_dictionary_full} reports this comparison for all three example splits. The two-image split is reported separately because \(u_1=-u_2\) leaves a single coefficient per token, measuring a scalar projection shift rather than a multi-direction reconstruction.

\subsection{Coefficient Signs of Key and Value Representations}

To align with the intervention in \S\ref{sec:directional_edit}, we additionally fit each condition using earlier-image directions constructed from its own current representations, and report the fraction of negative reconstruction coefficients in Tab.~\ref{tab:native_coefficients}. These are the quantities directly available to K-PCD and V-PCD at inference time. Negative coefficients are already common in the disabled condition due to the centered, jointly fitted construction. These frequencies describe how often the intervention selects a negative coefficient. 

\begin{table}[!t]
\centering
\small
\setlength{\tabcolsep}{4pt}
\caption{\textbf{Coefficient signs within a single forward pass.} Percentage of later-image token--earlier-image coefficients with a negative coefficient when each condition is fitted using its own earlier-image directions. Cells report original / disabled, followed by their difference in percentage points. Layer 0 is excluded to match the main analysis.}
\label{tab:native_coefficients}
\begin{adjustbox}{max width=\textwidth,center}
\begin{tabular}{@{}llccc@{}}
\toprule
Model & Site & Early & Middle & Late \\
\midrule
\multicolumn{5}{@{}l}{\textit{All examples} ($n=216$)}\\
LLaVA-OV-7B   & K & 74.9 / 69.0 ($+5.9$) & 93.9 / 65.0 ($+28.9$) & 87.3 / 63.5 ($+23.9$) \\
              & V & 73.7 / 71.1 ($+2.6$) & 93.2 / 71.4 ($+21.9$) & 85.7 / 74.1 ($+11.5$) \\
InternVL3-1B  & K & 77.9 / 73.2 ($+4.6$) & 83.4 / 80.6 ($+2.8$) & 91.6 / 89.4 ($+2.2$) \\
              & V & 73.0 / 73.9 ($-0.9$) & 89.3 / 85.6 ($+3.7$) & 82.9 / 80.9 ($+1.9$) \\
\midrule
\multicolumn{5}{@{}l}{\textit{Two images} ($n=145$)}\\
LLaVA-OV-7B   & K & 77.6 / 70.0 ($+7.6$) & 99.4 / 65.7 ($+33.7$) & 95.1 / 64.9 ($+30.1$) \\
              & V & 76.1 / 73.8 ($+2.2$) & 95.5 / 73.6 ($+21.9$) & 87.8 / 77.1 ($+10.7$) \\
InternVL3-1B  & K & 79.3 / 73.7 ($+5.6$) & 89.0 / 86.5 ($+2.5$) & 99.7 / 98.7 ($+1.0$) \\
              & V & 75.7 / 76.2 ($-0.5$) & 91.8 / 88.1 ($+3.7$) & 84.9 / 83.2 ($+1.7$) \\
\midrule
\multicolumn{5}{@{}l}{\textit{Three or four images} ($n=71$)}\\
LLaVA-OV-7B   & K & 69.4 / 67.0 ($+2.5$) & 82.7 / 63.6 ($+19.1$) & 71.6 / 60.4 ($+11.2$) \\
              & V & 68.9 / 65.5 ($+3.4$) & 88.6 / 66.8 ($+21.9$) & 81.4 / 68.1 ($+13.2$) \\
InternVL3-1B  & K & 75.0 / 72.3 ($+2.7$) & 72.0 / 68.7 ($+3.3$) & 75.0 / 70.4 ($+4.6$) \\
              & V & 67.5 / 69.2 ($-1.7$) & 84.2 / 80.5 ($+3.7$) & 78.8 / 76.3 ($+2.5$) \\
\bottomrule
\end{tabular}
\end{adjustbox}
\end{table}

\section{Full Results for Editing Negative Reconstruction Terms}
\label{app:directional_results}

The diagnostic in \S\ref{sec:directional_edit} evaluates LLaVA-OneVision-7B and Qwen2.5-VL-7B using bfloat16, SDPA, and batch size one. For each model, it selects 64 eligible Mantis multiple-choice examples in a fixed random order (seed 42), spanning two to four images. Each example is evaluated under the original branch and three editing strengths per site, without any contrastive score mixing.

At each layer, the edited branch constructs its own current earlier-image directions and coefficients before applying the editing rule (Eq.~\ref{eq:directional_probe}). Thus, $\alpha$ specifies an all-layer editing rule, with preceding edits naturally contributing to the representations in later layers. Strengthening, removal, and reversal use $\alpha=-0.5$, $0.5$, and $1$, respectively.

Tab.~\ref{tab:directional_details} provides the full margin and candidate-transition summary. The original mean margin is $0.9551$ for LLaVA-OV-7B and $2.2285$ for Qwen2.5-VL-7B. The largest reversal-induced losses coincide with more correct-to-incorrect than incorrect-to-correct candidate transitions at both sites in both models, consistent with these negative reconstruction terms supporting the correct answer's margin in this diagnostic.

\begin{table}[!t]
\centering
\small
\caption{\textbf{Detailed all-layer editing results.} All entries for a model use the same 64 examples. Transition columns count changes in candidate correctness relative to the original branch.}
\label{tab:directional_details}
\begin{adjustbox}{max width=\textwidth,center}
\begin{tabular}{lllrrrrrr}
\toprule
Model & Site & Operation & Mean $m_\alpha$ & Mean $g_\alpha$ & Median $g_\alpha$ & $g_\alpha>0$ (\%) & Right$\to$wrong & Wrong$\to$right \\
\midrule
LLaVA-OV-7B & K & Strengthen & 0.8778 & 0.0773 & 0.0060 & 50.0 & 7 & 2 \\
 & K & Remove negative & 0.7666 & 0.1885 & 0.1250 & 56.3 & 4 & 2 \\
 & K & Reverse negative & 0.2266 & 0.7285 & 0.6250 & 68.8 & 15 & 5 \\
 & V & Strengthen & 1.0166 & $-0.0615$ & 0.0000 & 40.6 & 3 & 3 \\
 & V & Remove negative & 0.6279 & 0.3271 & 0.1250 & 59.4 & 5 & 3 \\
 & V & Reverse negative & 0.3252 & 0.6299 & 0.3438 & 68.8 & 11 & 7 \\
\midrule
Qwen2.5-VL-7B & K & Strengthen & 1.5321 & 0.6964 & 0.1875 & 57.8 & 10 & 0 \\
 & K & Remove negative & 1.3672 & 0.8613 & 0.7500 & 71.9 & 12 & 1 \\
 & K & Reverse negative & 0.1562 & 2.0723 & 1.5000 & 73.4 & 25 & 3 \\
 & V & Strengthen & 2.1660 & 0.0625 & 0.0000 & 45.3 & 4 & 2 \\
 & V & Remove negative & 1.6758 & 0.5527 & 0.3750 & 62.5 & 7 & 1 \\
 & V & Reverse negative & 0.0186 & 2.2100 & 1.6875 & 78.1 & 32 & 1 \\
\bottomrule
\end{tabular}
\end{adjustbox}
\end{table}

\begingroup
\subsection{Expanded Margin Diagnostic}
\label{app:expanded_margin}

We also run the all-layer margin diagnostic on all 199 eligible Mantis
examples for each of LLaVA-OV-7B and Qwen2.5-VL-7B. The
eligible question identifiers are identical across the two models, and all
editing conditions use the same examples within each model. As in
\S\ref{sec:directional_edit}, the incorrect competitor is selected under the
original branch and held fixed across edits. Tab.~\ref{tab:expanded_margin}
reports candidate accuracy and mean correct-answer margin loss. Removal lowers
the mean margin at both sites in both models, and reversal lowers it further,
preserving the trend observed in the 64-example diagnostic.

\begin{table}[!t]
\centering
\small
\appendixTableSuffix{a}
\caption{\textbf{Expanded all-layer margin diagnostic} on all 199 eligible
Mantis examples per model. Each result is candidate accuracy (\%) / mean
correct-answer margin loss.}
\label{tab:expanded_margin}
\begin{tabular}{llrcc}
\toprule
Site & Operation & $\alpha$ & LLaVA-OV-7B & Qwen2.5-VL-7B \\
\midrule
--- & Original & $0$ & 62.31 / 0.000 & 74.37 / 0.000 \\
\midrule
K & Strengthen & $-0.5$ & 60.30 / 0.040 & 65.83 / 0.370 \\
K & Remove & $0.5$ & 59.80 / 0.277 & 68.34 / 0.634 \\
K & Reverse & $1.0$ & 45.73 / 0.754 & 46.23 / 1.949 \\
\midrule
V & Strengthen & $-0.5$ & 61.81 / $-0.079$ & 74.37 / 0.122 \\
V & Remove & $0.5$ & 55.78 / 0.490 & 69.35 / 0.565 \\
V & Reverse & $1.0$ & 47.74 / 0.781 & 37.69 / 1.971 \\
\bottomrule
\end{tabular}
\end{table}
\par
\endgroup

\begingroup
\subsection{Negative-Term Reversal With and Without Cross-Image Interaction}
\label{app:negative_term_sources}

We use 199 Mantis examples to examine how negative-term reversal relates to
direct cross-image attention. We first apply reversal ($\alpha=1$) separately
in the original and attention-disabled conditions of
\S\ref{sec:cia_analysis}. Tab.~\ref{tab:reversal_on_off} reports the mean
unedited correct-answer margin $m_0$ and the mean loss $g_\alpha$ after
reversal.

\begin{table}[!t]
\centering
\small
\appendixTableSuffix{b}
\caption{\textbf{Negative-term reversal with direct cross-image attention
enabled or disabled.} Each cell reports enabled / disabled.}
\label{tab:reversal_on_off}
\begin{tabular}{lccc}
\toprule
Model & Unedited $m_0$ & Key $g_\alpha$ & Value $g_\alpha$ \\
\midrule
LLaVA-OV-7B & 1.141 / 0.116 & 0.754 / $-0.026$ & 0.781 / $-0.027$ \\
Qwen2.5-VL-7B & 2.362 / 1.255 & 1.949 / 0.833 & 1.971 / 1.010 \\
\bottomrule
\end{tabular}
\end{table}

Reversal causes a larger mean margin loss with direct cross-image attention
enabled in all four model--site comparisons. In the disabled condition, the
loss is near zero for LLaVA-OV-7B, whose unedited margin is also small.
Qwen2.5-VL-7B still shows substantial losses in that condition, indicating
that negative terms can support the correct answer even when direct
cross-image attention is disabled. The unedited margins also differ between
conditions, limiting what the on/off comparison can attribute to the
interaction-induced coefficient change.

\paragraph{Reversing baseline and interaction-induced portions separately.}
For LLaVA-OV-7B, we use the fixed directions defined by the disabled condition
(\S\ref{app:predecessor}) to examine the baseline and interaction-induced
portions of the negative coefficients. The interaction-induced portion
accounts for 19\% of the negative coefficient mass for Keys and 11\% for
Values. Reversing that portion alone yields mean margin losses of 0.063 for
Keys and 0.008 for Values. Reversing the baseline portion alone yields losses
of 0.265 and 0.092, respectively. Both portions affect the answer margin in
this diagnostic. The inference-time edit acts on the current negative terms
using the current branch's directions
(Eq.~\ref{eq:ccd_signed_edit}).
\par
\endgroup

\section{Additional Design Ablations}
\label{app:design_ablations}

\subsection{Joint Key and Value Perturbations and Query Gating}

Tab.~\ref{tab:design_variants_full} expands the averages in Tab.~\ref{tab:design_variants} and adds a Query-gated variant. The comparison uses the complete Mantis split and fixed 600-example subsets of MuirBench and MIRB, shared across all variants. Parameter selection uses the 10\% selection subsets of the full benchmarks (21, 260, and 96 examples, respectively) employing the grid and tie-break rules from Appendix~\ref{app:evaluation_protocol}.

Joint editing applies the same rule to negative reconstruction terms in the current Key and Value representations within a single branch. The Query-gated variant retains the Key edit but adds a binary coefficient filter. This filter retains a selected coefficient only when its reversal increases the attention logit for the final prompt Query, accounting for the model's positional transformation. 

On these six settings, K-PCD reaches $51.01\%$ average accuracy, compared with $50.45\%$ after adding the Query gate (Tab.~\ref{tab:design_variants_full}). The original rule outperforms the Query gate in five of six comparisons, indicating that query-aware filtering does not improve on the unsupervised coefficient-based selection in these settings.

\begin{table}[!t]
\centering
\small
\caption{\textbf{Full results for joint editing and Query gating.} Generation accuracy (\%) on the comparison sets. Average gives equal weight to the six model--benchmark settings.}
\label{tab:design_variants_full}
\begin{adjustbox}{max width=\textwidth,center}
\begin{tabular}{llrrrrr}
\toprule
Model & Benchmark & $n$ & K-PCD & V-PCD & Joint K+V & K + Query gate \\
\midrule
LLaVA-OV-7B & Mantis & 217 & 64.06 & \textbf{64.98} & 64.52 & 63.59 \\
& MuirBench & 600 & \textbf{34.83} & 34.50 & 33.00 & 33.83 \\
& MIRB & 600 & 48.50 & \textbf{48.67} & 48.17 & 47.67 \\
InternVL3-8B & Mantis & 217 & 70.51 & \textbf{70.97} & 70.05 & 69.12 \\
& MuirBench & 600 & 37.83 & \textbf{39.83} & 38.00 & 37.50 \\
& MIRB & 600 & 50.33 & 50.67 & 50.17 & \textbf{51.00} \\
\midrule
\multicolumn{3}{l}{Average} & 51.01 & \textbf{51.60} & 50.65 & 50.45 \\
\bottomrule
\end{tabular}
\end{adjustbox}
\end{table}

\begingroup
\paragraph{Independent joint strengths.}
For LLaVA-OV-7B on Mantis, the original joint variant uses
$\alpha_K=\alpha_V=1.0$ and $\beta=0.1$. We additionally search
$\alpha_K,\alpha_V\in\{0.25,0.5,1.0\}$ and
$\beta\in\{0.02,0.05,0.1,0.3\}$ on the same 21-example selection subset.
The selected independent configuration is $\alpha_K=1.0$,
$\alpha_V=0.25$, and $\beta=0.3$. It does not improve the joint held-out
accuracy (Tab.~\ref{tab:independent_joint}).

\begin{table}[!t]
\centering
\small
\appendixTableSuffix{a}
\caption{\textbf{Independent joint-strength control} on the same 196 held-out
LLaVA-OV-7B/Mantis examples.}
\label{tab:independent_joint}
\begin{tabular}{lr}
\toprule
Method & Held-out accuracy (\%) \\
\midrule
Original joint & 63.78 \\
Independently tuned joint & 63.78 \\
K-PCD & 62.24 \\
V-PCD & 64.29 \\
\bottomrule
\end{tabular}
\end{table}
\par
\endgroup

\subsection{Editing the Shared Hidden Representation}

We also applied the same coefficient-based editing rule to the normalized hidden representations at each decoder layer, right before the Query, Key, and Value projections. This modified representation feeds all three projections, while the pre-normalization residual connection remains intact. This variant constructs its earlier-image directions and coefficients in the hidden representation space and utilizes the identical two-branch contrastive decoding rule.

Tab.~\ref{tab:hidden_editing} compares these scores with the K-PCD results from Tab.~\ref{tab:reproduced_performance}. Hidden-state editing obtains an average accuracy of $55.50\%$, trailing the $56.34\%$ achieved by K-PCD. This highlights the benefit of performing perturbations directly at the functional Key or Value sites rather than broadly across the shared hidden states.

\begin{table}[!t]
\centering
\small
\caption{\textbf{Hidden-state editing.} Generation accuracy (\%) in the four-setting control. K-PCD scores are directly sourced from Tab.~\ref{tab:reproduced_performance}.}
\label{tab:hidden_editing}
\begin{adjustbox}{max width=\textwidth,center}
\begin{tabular}{llrrr}
\toprule
Model & Benchmark & $n$ & K-PCD & Hidden-state edit \\
\midrule
Qwen2.5-VL-7B & Mantis & 217 & 71.43 & 70.51 \\
& MuirBench & 2600 & 46.42 & 45.38 \\
InternVL3-8B & Mantis & 217 & 70.51 & 69.12 \\
& MuirBench & 2600 & 37.00 & 37.00 \\
\midrule
\multicolumn{3}{l}{Average} & 56.34 & 55.50 \\
\bottomrule
\end{tabular}
\end{adjustbox}
\end{table}

\subsection{Attention-Masked Reference Branch (A-PCD)}
\label{app:apcd}

A-PCD shares the two-branch contrastive rule of Eq.~\ref{eq:ccd_decoding}, but its reference branch is the disabled condition of \S\ref{sec:cia_analysis}: direct attention from later-image to earlier-image visual tokens is masked, while text tokens attend to all images and the inputs, token positions, and model weights are unchanged. It therefore has no perturbation strength $\alpha$; the contrast strength $\beta$ is selected on the same 10\% selection subset and frozen for full-set evaluation. Tab.~\ref{tab:apcd_full} reports the full results next to K-PCD and V-PCD from Tab.~\ref{tab:reproduced_performance}. Averaged over the 28 settings, A-PCD reaches $51.13\%$, compared with $51.89\%$ for K-PCD and $51.69\%$ for V-PCD. It is below K-PCD in 20 settings and below V-PCD in 17, and it is above the better of the two in only 4 settings: three on QBench2 and one on MIRB.

\begin{table}[!t]
\small
\centering
\caption{\textbf{Attention-masked vs.\ representation-perturbed reference branches.} Accuracy (\%) on the four benchmarks under the protocol of \S\ref{subsec:experimental_setup}. A-PCD masks direct later-to-earlier image attention in the reference branch; K-PCD and V-PCD results are repeated from Tab.~\ref{tab:reproduced_performance}. Bold marks the best of the three variants in each column; averages weight all seven models equally.}
\label{tab:apcd_full}
\setlength{\tabcolsep}{4pt}
\setlength{\aboverulesep}{0pt}
\setlength{\belowrulesep}{0pt}
\renewcommand{\arraystretch}{1.08}
\begin{adjustbox}{max width=\textwidth,center}
\begin{tabular}{ll cc ccc cc >{\columncolor{gray!20}}c}
\toprule
\multirow{2}{*}{Dataset} &
\multirow{2}{*}{Method} &
\multicolumn{2}{c}{Qwen2.5-VL} &
\multicolumn{3}{c}{InternVL3} &
\multicolumn{2}{c}{LLaVA-OV} & \\
\cmidrule(lr){3-4}
\cmidrule(lr){5-7}
\cmidrule(lr){8-9}
& & 3B & 7B & 1B & 2B & 8B & 0.5B & 7B & \multirow{-2}{*}{Average} \\
\midrule
\multirow{3}{*}{Mantis}
& A-PCD & 57.14 & 70.05 & 47.47 & 52.07 & 68.66 & 41.01 & 64.06 & \avg{57.21} \\
& K-PCD (ours) & 58.53 & \textbf{71.43} & \textbf{53.46} & \textbf{56.22} & 70.51 & \textbf{47.00} & 64.06 & \avg{\textbf{60.17}} \\
& V-PCD (ours) & \textbf{60.83} & 70.97 & 49.77 & 53.92 & \textbf{70.97} & 43.32 & \textbf{64.98} & \avg{59.25} \\
\midrule
\multirow{3}{*}{MIRB}
& A-PCD & 56.66 & \textbf{63.78} & 38.49 & 44.79 & 52.32 & 31.58 & 48.19 & \avg{47.97} \\
& K-PCD (ours) & \textbf{57.28} & 63.05 & \textbf{38.60} & 44.79 & 52.53 & \textbf{31.99} & 48.09 & \avg{48.05} \\
& V-PCD (ours) & 56.66 & 62.54 & 37.56 & \textbf{45.72} & \textbf{53.04} & 31.79 & \textbf{49.43} & \avg{\textbf{48.11}} \\
\midrule
\multirow{3}{*}{MuirBench}
& A-PCD & 36.92 & 46.38 & 28.73 & 27.31 & 37.38 & 24.77 & 34.88 & \avg{33.77} \\
& K-PCD (ours) & 37.38 & \textbf{46.42} & \textbf{29.73} & \textbf{27.46} & 37.00 & \textbf{25.12} & 35.08 & \avg{\textbf{34.03}} \\
& V-PCD (ours) & \textbf{37.58} & 46.08 & 28.88 & 27.31 & \textbf{38.69} & 24.46 & \textbf{35.12} & \avg{34.02} \\
\midrule
\multirow{3}{*}{QBench2}
& A-PCD & \textbf{64.40} & 75.40 & \textbf{51.30} & 65.20 & 76.50 & 52.40 & \textbf{73.70} & \avg{\textbf{65.56}} \\
& K-PCD (ours) & 63.30 & 75.50 & 50.30 & \textbf{65.30} & \textbf{76.70} & \textbf{52.60} & 73.60 & \avg{65.33} \\
& V-PCD (ours) & 63.20 & \textbf{75.90} & 51.20 & 65.00 & 76.60 & 52.30 & 73.50 & \avg{65.39} \\
\midrule
\multicolumn{9}{l}{Overall average (28 settings): A-PCD 51.13, K-PCD \textbf{51.89}, V-PCD 51.69} & \\
\bottomrule
\end{tabular}
\end{adjustbox}
\end{table}

\begingroup
\paragraph{Held-out benchmark averages.}
Tab.~\ref{tab:apcd_heldout_summary} reports the seven-model average
accuracies for A-PCD, K-PCD, and V-PCD after excluding the fixed
10\% selection subset. All three methods are evaluated on the same
held-out examples within each model--benchmark setting.

\begin{table}[!t]
\centering
\small
\appendixTableSuffix{a}
\caption{\textbf{Held-out comparison with A-PCD.}
Accuracy (\%) averaged equally over seven models, excluding
the fixed 10\% selection subset.}
\label{tab:apcd_heldout_summary}
\begin{tabular}{lrrr}
\toprule
Benchmark & A-PCD & K-PCD & V-PCD \\
\midrule
Mantis & 56.49 & 57.22 & \textbf{58.16} \\
MIRB & 47.83 & \textbf{47.88} & 47.85 \\
MuirBench & 33.78 & 34.00 & \textbf{34.02} \\
QBench2 & \textbf{65.65} & 65.00 & 65.49 \\
\midrule
Average & 50.94 & 51.03 & \textbf{51.38} \\
\bottomrule
\end{tabular}
\end{table}

On held-out examples, K-PCD and V-PCD differ from A-PCD by
$+0.09$ and $+0.44$ percentage points on average, respectively.
The additional gains are concentrated on Mantis
(+0.73/+1.67 pp). Differences are small on MIRB
(+0.05/+0.02 pp) and MuirBench (+0.22/+0.24 pp),
while A-PCD performs better on QBench2.
Applying the paired bootstrap and randomization procedure of
Tab.~\ref{tab:paired_stats} to these held-out comparisons, with all 28
settings weighted equally and Holm correction across the two comparisons,
gives 95\% CIs of $[-0.106,+0.297]$ pp for K-PCD (Holm-adjusted $p=0.377$)
and $[+0.042,+0.808]$ pp for V-PCD ($p=0.058$).
\par
\endgroup

\section{Performance with More Input Images}
\label{app:image_count}

To examine robustness as image count increases, we split Mantis by image count (145 two-image examples; 71 with three or four; the single five-image example is excluded) and compare K-PCD and V-PCD with the three baselines on LLaVA-OV-7B and InternVL3-8B (Tab.~\ref{tab:image_count}). Our methods achieve the best or tied-best accuracy in every model and image-count group: K-PCD leads on two-image LLaVA-OV-7B and three--four-image InternVL3-8B, and V-PCD leads on two-image InternVL3-8B and matches the best result on three--four-image LLaVA-OV-7B. Our methods use two decoding branches for every image-count group, whereas image-wise aggregation such as FOCUS requires a number of branches that grows with image count; measured costs are reported in \S\ref{app:cost_lambda}.

\begin{table}[!t]
\centering
\small
\caption{\textbf{Accuracy by image count} on Mantis (\%). Two-image: 145 examples; three--four-image: 71 examples. Bold marks the best value in each column.}
\label{tab:image_count}
\begin{tabular}{lcccc}
\toprule
& \multicolumn{2}{c}{LLaVA-OV-7B} & \multicolumn{2}{c}{InternVL3-8B} \\
\cmidrule(lr){2-3} \cmidrule(lr){4-5}
Method & 2 img. & 3--4 img. & 2 img. & 3--4 img. \\
\midrule
VCD & 66.21 & 49.30 & 72.41 & 59.15 \\
DelimScaling & 68.97 & \textbf{54.93} & 69.66 & 60.56 \\
FOCUS & 68.97 & 50.70 & 70.34 & 60.56 \\
\midrule
K-PCD (ours) & \textbf{70.34} & 52.11 & 74.48 & \textbf{61.97} \\
V-PCD (ours) & 69.66 & \textbf{54.93} & \textbf{75.86} & 60.56 \\
\bottomrule
\end{tabular}
\end{table}

\section{Efficiency and Sensitivity to \texorpdfstring{$\lambda$}{lambda}}
\label{app:cost_lambda}

These are small-scale checks on LLaVA-OV-7B with fixed Mantis
subsets. They
are not intended as a comprehensive robustness study.

\paragraph{Efficiency.}
We measure 32 fixed Mantis samples with batch size 1 and greedy decoding. TTFT spans from input
preprocessing and branch construction to the first selected token, and
all timing points are CUDA-synchronized. TPOT is computed per sample as
(last-token time $-$ first-token time)/(tokens $-$ 1); since outputs are
short (4.3--4.6 tokens on average), TPOT rests on few decoding steps.
Peak memory is reset per sample, includes model weights, and is reported
as the maximum over samples; total time sums over samples.

\begin{table}[!t]
\centering
\small
\caption{\textbf{Efficiency comparison} (LLaVA-OV-7B, 32 Mantis samples).}
\label{tab:efficiency}
\begin{tabular}{lccccc}
\toprule
Method & TTFT (s) & TPOT (s) & Peak mem.\ (GiB) & Gen.\ tokens & Total (s) \\
\midrule
Vanilla      & 0.200 & 0.023 & 15.47 & 4.6 & 8.8 \\
DelimScaling & 0.202 & 0.023 & 15.47 & 4.6 & 8.9 \\
FOCUS        & 0.784 & 0.068 & 15.84 & 4.3 & 31.7 \\
\midrule
K-PCD (ours) & 0.415 & 0.044 & 15.59 & 4.5 & 17.9 \\
V-PCD (ours) & 0.424 & 0.044 & 15.59 & 4.6 & 18.3 \\
\bottomrule
\end{tabular}
\end{table}

K-PCD and V-PCD roughly double TTFT and total time relative to vanilla
decoding, consistent with their two decoding branches, and add about
0.12\,GiB of peak memory. On the same samples, FOCUS incurs about
$3.9\times$ TTFT, $3.6\times$ total time, and 0.37\,GiB additional peak
memory (Tab.~\ref{tab:efficiency}).

\paragraph{Sensitivity to $\lambda$.}
All experiments fix $\lambda=0.01$ without tuning. Because the
earlier-image directions are not orthogonal, the ridge term can affect
the fitted coefficients, including which ones are negative and hence
which terms are edited. We therefore check whether the edit depends on
this choice. On 64 fixed Mantis samples, we vary $\lambda\in\{0.001,0.01,0.1\}$ in
Eq.~\ref{eq:ccd_coefficients} while keeping direction construction,
edited layers, $\alpha$, and $\beta$ fixed. For the geometric
comparison, each layer's cached Key or Value states and earlier-image
directions are held fixed and only $\lambda$ changes; accuracy comes from
separate end-to-end decodes. Accuracy is on this 64-sample subset and is
not comparable to Tab.~\ref{tab:reproduced_performance}.

\begin{table}[!t]
\centering
\small
\caption{\textbf{Sensitivity to $\lambda$} (LLaVA-OV-7B, 64 Mantis
samples). Transitions and edit differences are relative to
$\lambda=0.01$; relative norm difference averages over nonzero
reference edits.}
\label{tab:lambda_sensitivity}
\begin{tabular}{lcccccc}
\toprule
Method & $\lambda$ & Acc.\ (\%) & W$\to$R / R$\to$W & Sign chg. & Rel.\ norm diff. & Cosine \\
\midrule
K-PCD & 0.001 & 65.6 & 1 / 1 & 0.28\% & 0.014 & 1.000 \\
K-PCD & 0.01  & 65.6 & --    & --     & --    & --    \\
K-PCD & 0.1   & 65.6 & 1 / 1 & 2.02\% & 0.106 & 0.997 \\
\midrule
V-PCD & 0.001 & 67.2 & 0 / 0 & 0.16\% & 0.013 & 1.000 \\
V-PCD & 0.01  & 67.2 & --    & --     & --    & --    \\
V-PCD & 0.1   & 65.6 & 0 / 1 & 1.32\% & 0.105 & 0.998 \\
\bottomrule
\end{tabular}
\end{table}

Across a 100-fold range of $\lambda$, fewer than 2.1\% of coefficients
change sign, the edit vectors remain nearly parallel
(cosine $\geq 0.997$), and accuracy changes by at most one sample
(Tab.~\ref{tab:lambda_sensitivity}). Within this range and setting, the
perturbation is thus insensitive to $\lambda$; broader validation is
left for future work.

\section{Random Editing Details}
\label{app:random_configs}

Tab.~\ref{tab:random_configs} lists the selected parameters for the independent comparison discussed in \S\ref{subsubsec:random_editing}. Each random candidate configuration matches the per-token edit norm of the PCD forward pass at that candidate's $\alpha$. The independent comparison evaluates separately selected configurations; the transfer comparison uses the identical $\alpha$ and $\beta$ values for PCD and its random counterpart.

\begin{table}[!t]
\centering
\small
\setlength{\tabcolsep}{10pt}
\caption{\textbf{Selected parameters for PCD and random editing on Mantis.} All configurations use every decoder layer.}
\label{tab:random_configs}
\begin{tabular}{llrrrr}
\toprule
& & \multicolumn{2}{c}{PCD} & \multicolumn{2}{c}{Random, independent} \\
\cmidrule(lr){3-4}\cmidrule(lr){5-6}
Model & Site & $\alpha$ & $\beta$ & $\alpha$ & $\beta$ \\
\midrule
LLaVA-OV-7B & K & 1.00 & 0.30 & 0.75 & 0.30 \\
& V & 1.00 & 0.10 & 1.00 & 0.02 \\
Qwen2.5-VL-7B & K & 1.00 & 0.02 & 1.00 & 0.30 \\
& V & 1.00 & 0.02 & 1.00 & 0.02 \\
InternVL3-8B & K & 1.00 & 0.30 & 0.50 & 0.30 \\
& V & 0.75 & 0.30 & 1.00 & 0.30 \\
\bottomrule
\end{tabular}
\end{table}

Tab.~\ref{tab:random_transfer} provides the parameter-transfer results. Under this protocol, PCD consistently maintains higher accuracy across all six comparisons, indicating that the coefficient-selected edit provides a more useful contrastive reference than magnitude-matched random editing in these settings.

\begin{table}[!t]
\centering
\small
\caption{\textbf{Random editing with transferred PCD parameters.} Generation accuracy (\%) on Mantis. $\Delta$ represents the percentage-point difference (PCD minus random).}
\label{tab:random_transfer}
\begin{tabular}{llrrr}
\toprule
Model & Site & PCD & Random & $\Delta$ \\
\midrule
LLaVA-OV-7B & K & 64.06 & 63.44 & $+0.61$ \\
& V & 64.98 & 64.21 & $+0.77$ \\
Qwen2.5-VL-7B & K & 71.43 & 70.81 & $+0.61$ \\
& V & 70.97 & 70.81 & $+0.15$ \\
InternVL3-8B & K & 70.51 & 68.36 & $+2.15$ \\
& V & 70.97 & 68.66 & $+2.30$ \\
\bottomrule
\end{tabular}
\end{table}

\section{Evaluation Protocol and Benchmark Coverage}
\label{app:evaluation_protocol}

\paragraph{Hyperparameter selection and generation.}
Following the validation protocol of DelimScaling~\citep{lee2026delimscale}, for K-PCD and V-PCD and each model--benchmark pair, we select $\alpha\in\{0.25,0.5,0.75,1.0\}$ and $\beta\in\{0.02,0.05,0.1,0.3\}$ on a fixed, randomly sampled 10\% subset with seed 42, then freeze the selected values for full-set evaluation. Ties prefer smaller $\beta$, followed by $\alpha$ closer to one, and then smaller $\alpha$. All methods use greedy generation in our experiments.

\paragraph{Baseline configuration selection.}
The three baselines are described in \S\ref{subsec:experimental_setup}. VCD~\citep{leng2024mitigating} retains its diffusion perturbation and adaptive plausibility constraint and selects among 16 configurations ($\alpha_{\mathrm{VCD}} \in \{0.5, 1.0\}$, $\beta_{\mathrm{VCD}} \in \{0.05, 0.1, 0.2, 0.3\}$, noise step $\in \{500, 999\}$) on the same 10\% subset, breaking ties toward its published defaults; it uses greedy decoding for this comparison. For DelimScaling~\citep{lee2026delimscale}, model-level layers are fixed across benchmarks, and scaling strengths are selected on the corresponding selection subset. FOCUS~\citep{park2025focus} uses the configurations published in its Table~C1 where available; for the remaining settings, it selects among 45 configurations ($\alpha_{\mathrm{FOCUS}} \in \{-0.8, -0.5, -0.3, -0.1, 0, 0.1, 0.3, 0.5, 0.8\}$, noise scale $\lambda_{\mathrm{FOCUS}} \in \{0.2, 0.4, 0.6, 0.8, 1.0\}$) on the same 10\% subset.

\paragraph{Benchmark coverage.}
We evaluate on four complementary multi-image benchmarks. \textit{Mantis}~\citep{jiang2024mantis} examines skills such as co-reference, comparison, and reasoning across images. \textit{MIRB}~\citep{zhao2024mirb} covers perception, visual knowledge, reasoning, and multi-hop reasoning. \textit{MuirBench}~\citep{wang2025muirbench} evaluates diverse multi-image tasks and relations, including minimally modified unanswerable counterparts that test whether models can identify insufficient evidence. \textit{QBench2}~\citep{zhang2024qbenchplus} focuses on low-level visual perception and quality comparisons between image pairs.

\begingroup
\paragraph{Dependence-preserving significance tests against FOCUS.}
We compare K-PCD and V-PCD with FOCUS~\citep{park2025focus} using stored
per-question correctness after excluding the fixed 10\% selection subset.
We pair predictions by question ID and weight all 28 model--benchmark
settings equally. Question draws are shared across models within each
benchmark, and MuirBench items are grouped with their minimally modified
counterparts. We compute confidence intervals using 20{,}000 cluster
bootstrap resamples and two-sided $p$-values using 100{,}000 cluster-level
sign-flip permutations (seed 42), with Holm correction across the two
comparisons.

\begin{table}[ht]
\centering
\caption{\textbf{Dependence-preserving significance tests against FOCUS on
held-out samples.} Accuracy (\%) is the equal-weight mean over all 28
model--benchmark settings. $\Delta$ is the paired difference (ours minus
FOCUS) in percentage points, computed before rounding the accuracies.}
\label{tab:paired_stats}
\small
\begin{tabular}{lcccccc}
\toprule
Comparison & Settings & FOCUS & Ours & $\Delta$ & 95\% CI & $p$ (Holm) \\
\midrule
K-PCD vs.\ FOCUS & 28 & 50.21 & 51.03 & $+0.818$ & $[+0.268, +1.360]$ & $0.00297$ \\
V-PCD vs.\ FOCUS & 28 & 50.21 & 51.38 & $+1.174$ & $[+0.590, +1.763]$ & $0.00016$ \\
\bottomrule
\end{tabular}
\end{table}

Both methods improve significantly over FOCUS (Tab.~\ref{tab:paired_stats}).
\par
\endgroup

\paragraph{Vanilla comparison.}
We also compare K-PCD and V-PCD with vanilla greedy decoding under the same evaluation protocol on Mantis, MIRB, and MuirBench (see Tab.~\ref{tab:vanilla_pcd}). To examine whether the gains persist beyond the 0.5B--8B range of the main evaluation, we additionally include InternVL3-14B. InternVL3-1B and QBench2 are omitted from this comparison, and the K-PCD and V-PCD entries for the remaining six models are taken from Tab.~\ref{tab:reproduced_performance}. Both methods improve over vanilla decoding in 20 of the 21 model--benchmark settings, with average gains of 4.40 points for K-PCD and 4.36 points for V-PCD. The gains carry over to InternVL3-14B on all three benchmarks, reaching 2.77 and 4.15 points on Mantis for K-PCD and V-PCD, respectively.

\begin{table}[!t]
\centering
\small
\caption{\textbf{Vanilla greedy decoding results.}}
\label{tab:vanilla_pcd}
\setlength{\tabcolsep}{5pt}
\renewcommand{\arraystretch}{1.05}
\begin{adjustbox}{max width=\textwidth,center}
\begin{tabular}{ll cc ccc cc}
\toprule
\multirow{2}{*}{Dataset} & \multirow{2}{*}{Method}
& \multicolumn{2}{c}{Qwen2.5-VL}
& \multicolumn{3}{c}{InternVL3}
& \multicolumn{2}{c}{LLaVA-OV} \\
\cmidrule(lr){3-4}\cmidrule(lr){5-7}\cmidrule(lr){8-9}
& & 3B & 7B & 2B & 8B & 14B & 0.5B & 7B \\
\midrule
\multirow{3}{*}{Mantis}
& Vanilla & 55.30 & 70.05 & 49.77 & 64.98 & 72.81 & 36.41 & 57.14 \\
& K-PCD   & \underline{58.53} & \textbf{71.43}
          & \textbf{56.22} & \underline{70.51} & \underline{75.58}
          & \textbf{47.00} & \underline{64.06} \\
& V-PCD   & \textbf{60.83} & \underline{70.97}
          & \underline{53.92} & \textbf{70.97} & \textbf{76.96}
          & \underline{43.32} & \textbf{64.98} \\
\midrule
\multirow{3}{*}{MIRB}
& Vanilla & 49.23 & 59.13 & 40.87 & 47.16 & 53.35 & 28.48 & 47.99 \\
& K-PCD   & \textbf{57.28} & \textbf{63.05}
          & \underline{44.79} & \underline{52.53} & \underline{56.14}
          & \textbf{31.99} & \underline{48.09} \\
& V-PCD   & \underline{56.66} & \underline{62.54}
          & \textbf{45.72} & \textbf{53.04} & \textbf{56.45}
          & \underline{31.79} & \textbf{49.43} \\
\midrule
\multirow{3}{*}{MuirBench}
& Vanilla & 30.38 & 43.08 & \textbf{28.04} & 31.62 & 38.88
          & 21.42 & 28.73 \\
& K-PCD   & \underline{37.38} & \textbf{46.42}
          & \underline{27.46} & \underline{37.00} & \textbf{41.50}
          & \textbf{25.12} & \underline{35.08} \\
& V-PCD   & \textbf{37.58} & \underline{46.08}
          & 27.31 & \textbf{38.69} & \underline{39.58}
          & \underline{24.46} & \textbf{35.12} \\
\bottomrule
\end{tabular}
\end{adjustbox}
\end{table}

\begingroup
\subsection{Recent and Larger Models}
\label{app:recent_large_models}

We add six model--benchmark settings by evaluating InternVL3.5-14B,
Qwen3-VL-32B-Instruct, and GLM-4.5V on Mantis and MIRB. GLM-4.5V is a
mixture-of-experts model whose language backbone has 106B total parameters and
12B activated parameters per token. Tab.~\ref{tab:recent_large_models} also
includes the three InternVL3-14B settings from Tab.~\ref{tab:vanilla_pcd}. All settings use the same selection and evaluation protocol as
the main experiments. K-PCD and V-PCD both improve over vanilla decoding in
all nine settings, with gains of up to $4.2$ percentage points.

\begin{table}[!t]
\centering
\small
\caption{\textbf{Evaluation on recent and larger models.} Accuracy (\%).}
\label{tab:recent_large_models}
\begin{tabular}{llrrr}
\toprule
Model & Benchmark & Vanilla & K-PCD & V-PCD \\
\midrule
InternVL3-14B & Mantis & 72.8 & 75.6 & \textbf{77.0} \\
& MIRB & 53.4 & 56.1 & \textbf{56.4} \\
& MuirBench & 38.9 & \textbf{41.5} & 39.6 \\
InternVL3.5-14B & Mantis & 73.7 & 75.1 & \textbf{76.0} \\
& MIRB & 59.0 & 60.2 & \textbf{60.5} \\
Qwen3-VL-32B-Instruct & Mantis & 74.7 & \textbf{76.0} & 75.6 \\
& MIRB & 64.3 & \textbf{65.8} & 65.6 \\
GLM-4.5V & Mantis & 77.4 & \textbf{78.3} & \textbf{78.3} \\
& MIRB & 65.8 & 66.8 & \textbf{66.9} \\
\bottomrule
\end{tabular}
\end{table}
\par
\endgroup

\begingroup
\subsection{Comparison with DEGAP}
\label{app:degap_comparison}

We evaluate DEGAP~\citep{seo2026degap}, K-PCD, and V-PCD on the same held-out examples for three
models and four benchmarks. Across the 12 settings, K-PCD and V-PCD average
59.07\% and 59.53\%, compared with 58.72\% for DEGAP
(Tab.~\ref{tab:degap_comparison}).
The mean gains over DEGAP are \(+0.34\) percentage points for K-PCD
(95\% CI \([-0.20,+0.88]\), Holm-adjusted \(p=0.216\)) and \(+0.81\) percentage
points for V-PCD (95\% CI \([+0.35,+1.26]\), Holm-adjusted \(p=0.00098\)).
We weight the 12 settings equally and compute confidence intervals with
20{,}000 paired bootstrap resamples and two-sided \(p\)-values with 100{,}000
paired randomization permutations. Both procedures keep each question together
across models and group MuirBench items with their counterparts. Holm correction
covers the two comparisons against DEGAP.

\begin{table}[!t]
\centering
\small
\caption{\textbf{Held-out comparison with DEGAP.} The fixed 10\% selection
subset is excluded from every score.}
\label{tab:degap_comparison}
\begin{tabular}{llrrr}
\toprule
Model & Benchmark & DEGAP & K-PCD & V-PCD \\
\midrule
Qwen2.5-VL-7B & Mantis & 71.43 & 71.43 & 70.92 \\
& MIRB & 60.02 & 62.43 & 61.74 \\
& MuirBench & 45.90 & 46.37 & 46.20 \\
& QBench2 & 75.33 & 75.00 & 75.56 \\
InternVL3-8B & Mantis & 66.84 & 68.37 & 69.39 \\
& MIRB & 51.66 & 52.00 & 52.35 \\
& MuirBench & 37.22 & 37.22 & 38.93 \\
& QBench2 & 76.22 & 76.33 & 76.44 \\
LLaVA-OV-7B & Mantis & 63.27 & 62.24 & 64.29 \\
& MIRB & 46.85 & 48.00 & 49.26 \\
& MuirBench & 35.38 & 35.30 & 35.30 \\
& QBench2 & 74.56 & 74.11 & 74.00 \\
\midrule
Average & 12 settings & 58.72 & 59.07 & 59.53 \\
\bottomrule
\end{tabular}
\end{table}
\par
\endgroup

\begingroup
\subsection{Cross-Benchmark Strength Transfer}
\label{app:mirb_transfer}

For each model and intervention site, we select $\alpha$ and $\beta$ on MIRB
and apply these two strengths to Mantis, MuirBench, and QBench2 without using
target-benchmark examples to select them. Target-tuned and transferred variants
are evaluated on the same held-out target examples. The transferred averages
remain close to target-benchmark selection and exceed FOCUS on average
(Tab.~\ref{tab:mirb_transfer}).

\begin{table}[!t]
\centering
\scriptsize
\caption{\textbf{MIRB-to-target strength transfer} on held-out target
examples.}
\label{tab:mirb_transfer}
\begin{adjustbox}{max width=\textwidth,center}
\begin{tabular}{llrrrrr}
\toprule
Model & Target & \shortstack{K-PCD\\target} & \shortstack{K-PCD\\transfer} &
\shortstack{V-PCD\\target} & \shortstack{V-PCD\\transfer} & FOCUS \\
\midrule
Qwen2.5-VL-7B & Mantis & 71.43 & 71.43 & 70.92 & 69.90 & 70.41 \\
& MuirBench & 46.37 & 46.15 & 46.20 & 46.45 & 45.64 \\
& QBench2 & 75.00 & 75.11 & 75.56 & 76.00 & 75.11 \\
InternVL3-8B & Mantis & 68.37 & 67.35 & 69.39 & 68.88 & 66.33 \\
& MuirBench & 37.22 & 37.31 & 38.93 & 38.93 & 36.75 \\
& QBench2 & 76.33 & 76.33 & 76.44 & 75.56 & 75.33 \\
LLaVA-OV-7B & Mantis & 62.24 & 63.78 & 64.29 & 65.82 & 62.24 \\
& MuirBench & 35.30 & 35.34 & 35.30 & 35.30 & 34.36 \\
& QBench2 & 74.11 & 74.22 & 74.00 & 74.22 & 73.89 \\
\midrule
Average & 9 settings & 60.71 & 60.78 & 61.22 & 61.23 & 60.01 \\
\bottomrule
\end{tabular}
\end{adjustbox}
\end{table}
\par
\endgroup

\section{Social Impact}
\label{appendix:social}
\textbf{Positive impact.}
This work clarifies how cross-image interaction shapes the visual Keys and Values used for generation, supporting more interpretable multi-image systems. As a training-free method with a fixed two-branch design, it can be added to existing MLLMs without retraining and may benefit comparison-heavy applications such as change tracking in medical or remote-sensing images and document analysis.

\textbf{Potential negative impact.}
Stronger cross-image reasoning carries dual-use risks, such as re-identifying individuals across photographs or producing misleading visual comparisons. Since this work introduces no new data or model weights and only perturbs internal representations of public models at inference time, we do not expect it to meaningfully shift their risk profile. Contrastive decoding also does not correct errors or biases in the base model (\S\ref{app:limitations}).

\section{Asset Licenses and Usage Terms}
\label{Appendix:License}
We use only publicly released models and benchmarks, subject to their respective licenses and usage terms. Qwen2.5-VL-7B~\citep{bai2025qwen25vl} and LLaVA-OneVision-0.5B/7B~\citep{li2024llavaonevision} are released under \href{https://www.apache.org/licenses/LICENSE-2.0}{Apache-2.0}. Qwen2.5-VL-3B~\citep{bai2025qwen25vl} is released under the \href{https://huggingface.co/Qwen/Qwen2.5-VL-3B-Instruct/blob/main/LICENSE}{Qwen Research License Agreement}, which permits use for non-commercial research and evaluation purposes; our use falls within these terms. InternVL3-1B/2B/8B~\citep{zhu2025internvl3} are released under the \href{https://opensource.org/license/mit/}{MIT} license, and their Qwen2.5 language components are released under \href{https://www.apache.org/licenses/LICENSE-2.0}{Apache-2.0}. 

The Mantis~\citep{jiang2024mantis} codebase and evaluation resources are released under \href{https://www.apache.org/licenses/LICENSE-2.0}{Apache-2.0}. MuirBench~\citep{wang2025muirbench} is released under \href{https://creativecommons.org/licenses/by/4.0/}{CC BY 4.0}, with instances derived from existing datasets following the licenses of their original sources (\eg, \href{https://creativecommons.org/licenses/by-nc/4.0/}{CC BY-NC 4.0} for SEED-Bench- and GeneCIS-derived instances). MIRB~\citep{zhao2024mirb} and QBench2~\citep{zhang2024qbenchplus} are publicly released by their authors for benchmarking the multi-image and low-level visual abilities of MLLMs, and we use them solely for academic evaluation in accordance with the terms stated in their official releases. 

\section{Limitations and Future Work}
\label{app:limitations}

While K-PCD and V-PCD improve accuracy across diverse models and benchmarks, our study has several limitations. First, like other contrastive decoding methods, PCD requires an additional decoding branch to obtain the perturbed reference distribution. The number of branches is fixed at two regardless of image count, whereas image-wise aggregation methods such as FOCUS~\citep{park2025focus} require a number of branches that grows with image count. Actual runtime and memory still depend on input length and the per-layer perturbation; in a small-scale measurement on LLaVA-OV-7B, PCD roughly doubles TTFT and total decoding time relative to vanilla decoding with about 0.12\,GiB additional peak memory, compared with $3.9\times$ TTFT for FOCUS (\S\ref{app:cost_lambda}). Second, the perturbation and contrast strengths ($\alpha$ and $\beta$) are selected on a selection subset and held fixed during evaluation. Inspired by adaptive allocation in AdaLoRA~\citep{zhang2023adalora}, future work could set them per instance based on the complexity of cross-image interactions in the prompt. Finally, our analysis centers on a discrete number of images, but the geometric dynamics we characterize offer a first step toward understanding temporal interactions in video~\citep{lin2024videollava,cheng2024videollama2}. Extending the editing of negative reconstruction terms to video-language tasks, where inter-frame interactions are dense and highly redundant~\citep{wang2024retake}, is a promising direction for training-free hallucination mitigation in video question answering~\citep{zhang2024eventhallusion,li2025vidhalluc}.

\end{document}